\documentclass{article}

\usepackage[T1]{fontenc}
\usepackage{microtype}
\usepackage{graphicx}
\usepackage{subcaption}
\usepackage{booktabs}
\usepackage[hyperfootnotes=false]{hyperref}
\usepackage{amsmath}
\usepackage{amssymb}
\usepackage{mathtools}
\usepackage{amsthm}
\usepackage{multirow}
\usepackage{array}
\usepackage{tabularx}
\usepackage[table]{xcolor}
\definecolor{ouraccent}{HTML}{0F4C75}
\usepackage{listings}
\usepackage[capitalize,noabbrev]{cleveref}

\usepackage[preprint]{icml2027}
\hypersetup{
  pdfsubject={},
  pdfauthor={Yuxiang Wei, Zundong Wu, Weiyu Sun, Qizhen Lan, Yanteng Zhang, Vince D. Calhoun}
}
\makeatletter
\renewcommand{\printAffiliationsAndNotice}[1]{\global\icml@noticeprintedtrue
  \stepcounter{@affiliationcounter}%
  {\let\thefootnote\relax\footnotetext{\hspace*{-\footnotesep}#1%
    \forloop{@affilnum}{1}{\value{@affilnum} < \value{@affiliationcounter}}{%
      \ifnum\value{@affilnum}>1, \fi\textsuperscript{\arabic{@affilnum}}\csname @affilname\the@affilnum\endcsname}.%
    \par\medskip\noindent\textit{Preprint.}}}}
\makeatother
\DeclareMathSizes{8}{9}{7}{5}
\DeclareMathSizes{8.5}{9}{7}{5}
\renewcommand{\algorithmiccomment}[1]{\hfill\textcolor{black!55}{\small\textit{// #1}}}

\icmltitlerunning{Neural Space Programming}

\begin{document}

\twocolumn[
\icmltitle{Neural Space Programming:\texorpdfstring{\\}{}
Compiling Natural Language into Biological Neural Systems}

\begin{icmlauthorlist}
\vskip -6pt
\icmlauthor{Yuxiang Wei}{gatech,trends}
\icmlauthor{Zundong Wu}{gatech,trends}
\icmlauthor{Weiyu Sun}{gatech}
\icmlauthor{Qizhen Lan}{uthealth}
\icmlauthor{Yanteng Zhang}{trends}
\icmlauthor{Vince D. Calhoun}{trends}
\end{icmlauthorlist}
\vskip 2pt
\centerline{\small
  \href{https://yuxiangwei0808.github.io/Neural-Space-Programming/}{%
    \raisebox{-0.21em}{\includegraphics[height=1.12em]{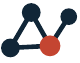}}\enspace
    \textcolor{black}{\textbf{Project page:}}~%
    \textsf{yuxiangwei0808.github.io/Neural-Space-Programming/}}}

\icmlaffiliation{gatech}{Georgia Institute of Technology}
\icmlaffiliation{trends}{Center for Translational Research in Neuroimaging and Data Science}
\icmlaffiliation{uthealth}{University of Texas Health Science Center at Houston}
\icmlkeywords{Neural Space Programming, Biological Neural Systems, Mechanistic Interpretability, Causal Intervention, Large Language Models}

\vskip 0.19in
]

\printAffiliationsAndNotice{}

\begin{abstract}
We introduce \emph{Neural Space Programming} (NSP), in which frontier large language models (LLMs) translate written behavioral descriptions into standalone simulated biological neural systems. The LLM writes compact wiring code for neurons and synapses, compiled once into a static network that acts independently in simulation. Without gradient training, frontier GPT and Gemini models synthesize complete neural systems across odor learning, 2D navigation, and six-legged walking, averaging 87.2\% and 75.7\% task accuracy. Under the same biological constraints, gradient and reinforcement learning average only 17.8\% despite orders of magnitude more simulation. NSP produces sparse circuits that can be audited before simulation: from raw compiled weights alone, an independent LLM pinpoints which neurons and synapses drive specific memories and behaviors in 92.0\% of passing networks, identifying causal targets without running the system. Because each behavior maps to an identifiable subcircuit, these compiled networks work like modular hardware: direct edits in weight space alter a single behavior, add a new one without rebuilding, or transplant modules across independent systems without retraining. NSP extends weight-space programming to continuous-time, closed-loop systems, turning plain-language specifications into inspectable, reusable neural circuits.
\end{abstract}

\section{Introduction}
\label{sec:intro}

Modern neural systems are powerful to train yet difficult to inspect, update, or reuse once built. Optimization discovers multi-behavior solutions from data, yet entangles roles across dense weights that require reverse-engineering to understand and retraining whenever requirements change \citep{sussillo2013opening,driscoll2024flexible,lappalainen2024connectome}. Neural compilers such as the Neural Engineering Framework and Tracr produce explicit, inspectable weights, yet require researchers to hand-author equations or algorithms \citep{eliasmith2003neural,eliasmith2012large,lindner2023tracr}. Recent weight-space programming methods use language models to synthesize weights directly, but remain confined to static, discrete mappings rather than continuous-time, closed-loop control \citep{takehi2026sparks,lehmann2026compiling,goworek2026replicating}. In simulated biological neural systems, this tension is acute: researchers need multi-behavior circuits under strict biophysical constraints that can be inspected, perturbed causally, and updated without retraining from scratch.

\begin{figure*}[t]
  \centering
  \includegraphics[width=0.90\textwidth]{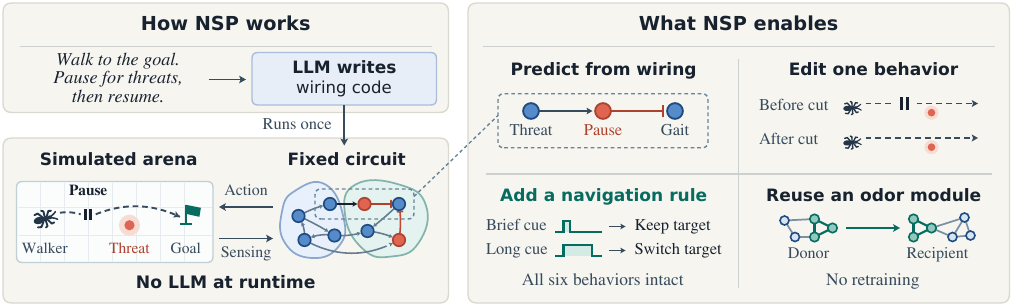}
  \vspace{-4pt}
  \caption{\textbf{Neural Space Programming (NSP).} An LLM writes wiring code that runs once to construct a standalone neural circuit. We identify the walker's pause pathway before simulation and cut it without disrupting gait. A navigator gains a cue filter while retaining all six original behaviors. An odor recognizer transfers between networks without retraining.}
  \label{fig:overview}
  \vspace{-6pt}
\end{figure*}

We introduce \emph{Neural Space Programming} (NSP), where frontier large language models (LLMs) translate plain-language behavioral descriptions directly into simulated biological neural systems (\Cref{fig:overview}). Rather than acting as a runtime controller, the LLM writes compact Python wiring code specifying neuron properties and synapses. Running this script once outputs a static compiled network that acts independently in simulation, sustaining memory and online adaptation purely through ongoing neural activity \citep{wang2018prefrontal}.

We evaluate NSP across three domains. In \emph{odor learning}, a rate network learns which scents are attractive or aversive and reverses preferences when outcomes switch. In \emph{2D navigation}, a graded network remembers a chemical target while steering through an arena and executing touch reflexes. In \emph{six-legged walking}, a hybrid network coordinates 42 joint torques in a 3D physics simulator, pausing on an approaching threat before resuming toward a cued direction.

Without gradient training, frontier GPT and Gemini models synthesize complete systems across all three domains, averaging 87.2\% and 75.7\% task accuracy with orders of magnitude fewer simulations than gradient and reinforcement learning under the same biological constraints, which average 17.8\% (\Cref{tab:systems}). Moreover, NSP produces sparse, modular circuits that can be inspected before simulation, edited directly in weight space, and reused across systems. First, from the compiled network alone (neurons and weights, with no code or simulator access), an independent LLM locates memory neurons and control synapses in 92.0\% of passing networks before simulation. Second, small edits to compiled weights alter one behavior while sparing others, and add a new behavior while keeping existing ones intact where rebuilding from scratch often misses them. Third, modules transplant directly between independently built systems without retraining in 80.2\% of compatible exchanges.

We make three main contributions:\par\nopagebreak
\vspace{-4pt}
\begingroup
\setlength{\parskip}{0pt}
\setlength{\topsep}{2pt}
\setlength{\partopsep}{0pt}
\begin{itemize}
  \setlength{\itemsep}{2pt}
  \setlength{\parsep}{0pt}
  \item \textbf{Neural Space Programming.} We introduce a synthesis paradigm in which LLMs compile behavioral descriptions into standalone biological neural circuits, replacing gradient training with explicit wiring and zero runtime code.
  \item \textbf{Training-free multi-domain synthesis.} We synthesize multi-behavior neural circuits across three biological domains, outperforming gradient and reinforcement learning with orders of magnitude fewer simulations.
  \item \textbf{Modular circuit engineering.} We establish causal workflows that replace post-hoc reverse-engineering and retraining with direct circuit maintenance: compiled networks can be read before simulation, edited locally to alter or add behaviors, and reused across systems.
\end{itemize}
\endgroup

\section{Neural Space Programming}
\label{sec:method}

NSP separates LLM-authored wiring code from the standalone compiled network it builds. Given a fixed environment, biophysical neuron model, and sensory-motor interface, the LLM writes wiring code that compiles into one integrated neural system coordinating every required behavior.

\subsection{Simulated Biological Neural Systems}
\label{sec:model}

Each synthesized system is a network of $N$ neurons whose state $\mathbf{s}(t)$ evolves continuously in response to recurrent inputs and sensory signals $\mathbf{x}(t)$:
\begin{equation}
  \dot{\mathbf{s}}(t) = f\big(\mathbf{s}(t),\, \mathbf{x}(t),\, \theta\big), \qquad \mathbf{y}(t) = g\big(\mathbf{s}(t)\big),
  \label{eq:system}
\end{equation}
where $\theta$ holds all static neuron and synaptic parameters and $\mathbf{y}(t)$ drives actions. We instantiate NSP across three biophysical neuron models, all starting from rest with short membrane time constants and fixed synapses so multi-second memory, online learning, and locomotion must arise purely from recurrent activity \citep{wang2018prefrontal}:
\begin{itemize}
  \setlength\itemsep{2pt}
  \setlength\parskip{0pt}
  \item \textbf{Rate networks with Dale's law (odor learning).} Neurons have bounded firing rates $r_i(t) \in [0, 1]$ governed by leaky rate dynamics with nonnegative outgoing weights from excitatory neurons and nonpositive weights from inhibitory neurons ($\tau_i \le 1$\,s):
  \begin{equation}
    \tau_i \dot{r}_i(t) = -r_i(t) + \mathrm{clip}\!\big(z_i(t),\, 0,\, 1\big),
    \label{eq:ode}
  \end{equation}
  where $z_i(t) = \sum_j W_{ij} r_j(t) + \sum_p U_{ip} x_p(t) + b_i$, with recurrent weights $W$, sensory weights $U$, and bias $b_i$.
  \item \textbf{Conductance-based graded networks with gap junctions (2D navigation).} Membrane voltages $v_i(t)$ evolve via chemical synapses and bidirectional electrical gap junctions ($\tau_{m,i} \le 250$\,ms, with ongoing current noise $\eta_i(t)$):
  \begin{multline}
    \tau_{m,i}\dot{v}_i = (E_{\text{leak},i} - v_i) - g_i^{\text{exc}} v_i + g_i^{\text{inh}}(-80 - v_i) \\
    + \sum_j G^{\text{gap}}_{ij}(v_j - v_i) + b_i + I_{\text{ext},i} + \eta_i(t),
    \label{eq:nav_ode}
  \end{multline}
  where $E_{\text{leak},i}$ is the leak potential, $b_i$ is bias, $I_{\text{ext},i}$ carries external sensory input, and graded sigmoid synaptic release $s_i = \sigma(\beta_i (v_i - v_{\text{th},i}))$ drives excitatory and inhibitory conductances $g_i^{\text{exc}} = \sum_j W^{\text{exc}}_{ij} s_j$ and $g_i^{\text{inh}} = \sum_j W^{\text{inh}}_{ij} s_j$ (reversal potentials $0$ and $-80$\,mV).
  \item \textbf{Hybrid spiking and graded networks (six-legged walking).} A 1,024-neuron Dale's-law network combines leaky integrate-and-fire spiking neurons (threshold crossing, voltage reset, and refractory period) and continuous graded neurons interacting through exponentially decaying excitatory and inhibitory conductances with a fixed 1\,ms transmission delay ($\tau_{m,i} \le 80$\,ms) and membrane noise, driving 42 continuous joint torques in a 3D physics simulator.
\end{itemize}
Across all domains, full passes must hold at two numerical integration step sizes to rule out discrete-step artifacts.

\subsection{Sandboxed Wiring Synthesis}
\label{sec:synthesis}

The prompt specifies what to remember. The LLM designs the memory circuit (\Cref{alg:wiring}).

\begin{algorithm}[ht]
\caption{Programming Odor Memory with NSP}
\label{alg:wiring}
\small
\textbf{Behavioral requirement.} Remember whether each odor predicts reward or punishment. When an outcome changes, update that odor's memory and preserve the others.
\par\smallskip
\textbf{Generated wiring code} (simplified)
\begin{algorithmic}[1]
  \FOR[one slot per odor]{$s = 1$ \textbf{to} $4$}
    \STATE $m_s \gets \textsc{AddNeuron}(\mathrm{E},\,b=-1)$ \COMMENT{memory cell}
    \STATE $\textsc{AddSynapse}(\texttt{reward}_s \to m_s,\, +8)$ \COMMENT{activate}
    \STATE $\textsc{AddSynapse}(m_s \to m_s,\, +3)$ \COMMENT{remember}
    \STATE $\textsc{AddSynapse}(\texttt{punish}_s \to m_s,\, -8)$ \COMMENT{erase}
  \ENDFOR
\end{algorithmic}
\end{algorithm}

The loop creates one memory cell per odor, where $\texttt{reward}_s$ (excitatory) and $\texttt{punish}_s$ (inhibitory) abbreviate odor--outcome coincidence neurons. Rewarding odor~A activates its cell, which stays active through self-excitation. If A is then punished and B rewarded, the preference reverses without any weight changes.

The sandbox runs each wiring script once to extract the static network parameters $\theta$. It enforces three rules.
\begin{itemize}
  \setlength\itemsep{2pt}
  \setlength\parskip{0pt}
  \item \textbf{No hidden search or runtime logic.} Only deterministic loops and arithmetic are permitted. External libraries, randomness, optimization loops, and runtime callbacks are blocked.
  \item \textbf{Biophysical validation.} The sandbox extracts static parameter arrays and verifies determinism, neuron limits, weight bounds, and constraints such as Dale's law.
  \item \textbf{Standalone execution.} Once $\theta$ is extracted, both the LLM and wiring code are discarded, and all evaluation runs purely on $\theta$ inside the fixed simulator.
\end{itemize}

We match two synthesis regimes to task complexity. Odor learning uses \emph{single-shot synthesis}: one attempt with zero simulator feedback. Navigation and six-legged walking use \emph{iterative revision} (up to 5 attempts in navigation and up to 10 in walking), returning only scalar pass rates and summary metrics on a public development split (never neural trajectories, gradients, or held-out cases). Revision stops at the first attempt passing all development criteria, or picks the highest-scoring development attempt, for a single held-out evaluation (details in \Cref{app:setup}).

\section{Experimental Setup}
\label{sec:setup}

Full simulator parameters, step sizes, and pass criteria appear in \Cref{tab:domains} and \Cref{app:setup}.

\subsection{Evaluation Domains}
\label{sec:domains}

\paragraph{Odor learning.}
A rate network receives left and right odor patterns (each activating 6 of 36 receptors) alongside attractive or aversive outcome signals, choosing a side through left and right output neurons. Starting from silence, it must learn unfamiliar preferences across two odor pairs within one continuous simulation with fixed weights, hold them across a delay longer than any neuron's decay time, and reverse one pair when outcomes flip while retaining the other. A context input must also switch the same network on demand between requiring near-exact matches and generalizing to odors with several altered receptors. To rule out built-in side or odor biases, we verify that preferences vanish when outcomes are withheld or neural activity is erased after training, and invert cleanly when attractive and aversive outcome inputs are swapped.

\vspace{-6pt}
\paragraph{2D navigation.}
A graded network with chemical synapses and gap junctions steers an agent across a 2D arena mapped by a smooth chemical gradient from 0 to 1. Alongside following the gradient without a cue (uncued chemotaxis), early cues set a target concentration (low $0.20$ or high $0.80$) to hold in neural activity across a long delay. To test memory alongside fast reflexes, two mid-simulation physical touches to the front or back must trigger reversal or acceleration, with a second early cue choosing between the default and swapped front/back reflex mapping.

\vspace{-6pt}
\paragraph{Six-legged walking.}
A hybrid graded-and-spiking network drives 42 continuous joint torques on a physics-simulated six-legged body \citep{wangchen2024neuromechfly}. One network must walk upright, remember an initial directional cue, pause for an approaching threat, and resume steering toward the cued direction afterward. To rule out a fixed turning bias, a mid-simulation reset control zeroes all neural activity while keeping the body walking, which must erase steering unless the directional cue repeats.

\begin{table*}[!t]
  \centering
  \caption{\textbf{NSP versus training under the same neuron and wiring limits.} \emph{Task accuracy} (primary) averages accuracy on each domain's main combined-behavior test across all runs. \emph{Full pass} requires every behavior, integration step size, and control simultaneously. \emph{Simulations} reports mean pre-test simulations per network during synthesis or training (odor NSP is single-shot with zero simulator feedback; walking PPO reports 10\,ms control steps, averaging 4.73M simulated seconds per run versus 12.6k--13.8k\,s for NSP; baseline settings in \Cref{app:baselines}).}
  \label{tab:systems}
  \footnotesize
  \setlength{\tabcolsep}{3.5pt}
  \renewcommand{\arraystretch}{1.13}
  \begin{tabular*}{\linewidth}{@{\extracolsep{\fill}}llrrrlrrr@{}}
    \toprule
    & \multicolumn{4}{c}{\textbf{\color{ouraccent}NSP (proposed)}} & \multicolumn{4}{c}{\textbf{Trained baseline}}\\
    \cmidrule(lr){2-5}\cmidrule(l){6-9}
    \textbf{Domain} & \textbf{Builder} & \textbf{Task acc.} & \textbf{Full pass} & \textbf{Simulations} & \textbf{Training} & \textbf{Task acc.} & \textbf{Full pass} & \textbf{Simulations}\\
    \midrule
    \multirow{2}{*}{Odor learning} & GPT & \textbf{89.0\%} & 87.5\% (14/16) & 0 (1-shot) & \multirow{2}{*}{BPTT} & \multirow{2}{*}{\textbf{42.4\%}} & \multirow{2}{*}{0.0\% (0/16)} & \multirow{2}{*}{34.6M}\\
    & Gemini & \textbf{100.0\%} & 100.0\% (16/16) & 0 (1-shot) & & & & \\
    \midrule
    \multirow{2}{*}{2D navigation} & GPT & \textbf{97.3\%} & 63.3\% (19/30) & 1,013 & \multirow{2}{*}{BPTT} & \multirow{2}{*}{\textbf{0.0\%}} & \multirow{2}{*}{0.0\% (0/30)} & \multirow{2}{*}{1.4M} \\
    & Gemini & \textbf{97.0\%} & 60.0\% (6/10) & 600 & & & & \\
    \midrule
    \multirow{2}{*}{Walking} & GPT & \textbf{75.3\%} & 40.0\% (8/20) & 624 & \multirow{2}{*}{PPO} & \multirow{2}{*}{\textbf{11.0\%}} & \multirow{2}{*}{0.0\% (0/15)} & \multirow{2}{*}{468M steps}\\
    & Gemini & \textbf{30.0\%} & 20.0\% (2/10) & 680 & & & & \\
    \bottomrule
  \end{tabular*}
\end{table*}

\subsection{Models and Evaluation Protocol}
\label{sec:eval_protocol}

\paragraph{Models and metrics.}
We evaluate frontier GPT (GPT-6 Astra, GPT-6.1 Sol) and Gemini (Gemini 4 Neon) models in isolated, tool-free sessions outside any project directory (protocol details in \Cref{app:setup}). Our primary metric is \emph{task accuracy}: mean accuracy on each domain's main combined-behavior test across all runs (zero for invalid builds). Alongside it, \emph{full-specification pass rate} (\emph{full pass}) is the share of runs (counting invalid builds as failures) passing every required behavior, integration step size, and control simultaneously, and \emph{simulations} counts mean pre-test simulations used per network during synthesis or training.

\vspace{-3pt}
\paragraph{Optimization baselines.}
We compare NSP with networks trained under the same neuron and wiring limits, using backpropagation through time (BPTT) for the differentiable odor and navigation simulators and proximal policy optimization (PPO) for the non-differentiable 3D walking simulator (\Cref{tab:systems}; training and compute details in \Cref{app:baselines}). Simulations measure sample efficiency rather than total compute, since NSP uses hosted LLM inference plus CPU evaluation while baselines train on GPUs.

\vspace{-3pt}
\paragraph{Structural and causal tests.}
Before simulation, GPT-6.1 Sol, without simulator access, reads only the compiled network (raw neuron parameters, weights, and fixed sensory--motor labels, without code or names) to locate memory neurons and internal control synapses for one secondary behavior (preference reversal, a touch reflex, or threat pause), compared against code-included controls. We verify predictions live against matched random controls via mid-simulation memory-neuron swaps and permanent synapse cuts, and test modularity by transplanting subcircuits between independently built networks without retraining.

\section{Results}
\label{sec:construction}

\subsection{Behavioral Performance and Specification~Following}
\label{sec:perf}
\label{sec:ladder}
\label{sec:hexapod}

\paragraph{Performance across domains.}
Both GPT and Gemini built networks that passed all requirements in each domain. NSP used fewer simulations and achieved higher task accuracy than the trained baselines (\Cref{tab:systems}).

\begin{figure*}[!t]
  \centering
  \includegraphics[width=\textwidth]{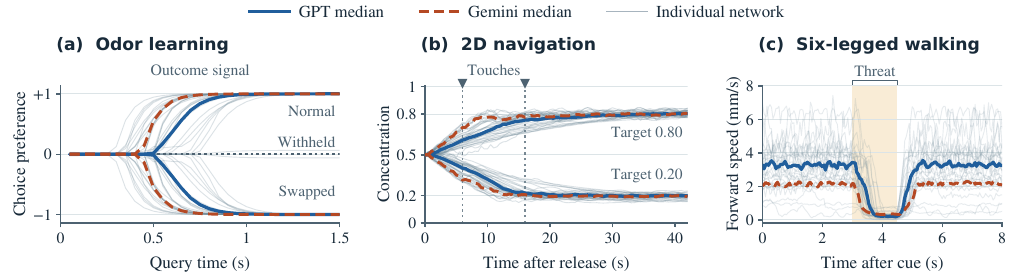}
  \vspace{-5pt}
  \caption{\textbf{NSP networks learn, navigate, and respond to threats.}
  \textbf{(a)}~Positive values indicate a preference for the odor normally paired with a reward. Swapping outcomes reverses the preference. Withholding them leaves no preference.
  \textbf{(b)}~After a 2\,s cue and a 20\,s delay, navigators approach the cued concentration despite two touches.
  \textbf{(c)}~Median walking speed drops nearly to zero during a threat and recovers afterward.
  Faint curves show individual valid networks.}
  \label{fig:behavior}
  \vspace{-4pt}
\end{figure*}

\paragraph{Odor learning.}
NSP networks learned and reversed preferences within one episode. No preference remained after a reset or when outcomes were withheld (\Cref{fig:behavior}a). BPTT networks switched correctly between strict matching and generalization on 42.4\% of altered-odor pairs.

\paragraph{2D navigation.}
After a 2\,s cue and a 20\,s delay, NSP navigators reached the remembered target despite two touches (\Cref{fig:behavior}b). Most NSP failures involved uncued chemotaxis alone. Across the separate GPT and Gemini test panels, BPTT networks scored 91.8--94.0\% on touch reflexes but 0\% on the delayed target test and the combined task (\Cref{tab:base_nav}).

\paragraph{Six-legged walking.}
NSP walkers paused under threat, then resumed in the cued direction (\Cref{fig:behavior}c). Resetting activity erased steering until the cue returned. PPO networks passed 80.1\% of upright walking cases and 23.7\% of cued steering cases. None of the 15 runs passed all tests (\Cref{tab:base_walk}).

\paragraph{Following the specification.}
To test whether NSP follows the prompt or reuses a fixed strategy, we asked GPT and Gemini to build networks for the same odor task while changing only the rule for altered odors. In context~0, networks must decline; in context~1, they choose the rewarded side if both presented odors satisfy the rule and decline otherwise. \emph{Similarity} requires an altered odor to match one learned odor clearly better than any runner-up, whereas \emph{Value agreement} requires its two closest learned odors to predict the same outcome. Because the rules agree on two of four cases (clear agreeing and close conflicting), following one perfectly scores 50\% under the other. In context~1, when matches were clear but outcomes conflicted, networks built for similarity chose the rewarded side on 96.9\% of trials while those built for value agreement always declined, and the pattern reversed for close matches with agreeing outcomes (\Cref{tab:odor_rules}).

\begin{table}[!b]
  \centering
  \caption{\textbf{NSP networks follow the specification.} We prompt 32 new single-shot odor networks per rule (16 GPT, 16 Gemini) and score identical queries under both rules across contexts. Following one rule perfectly scores 50\% under the other.}
  \label{tab:odor_rules}
  \small
  \begin{tabular*}{\linewidth}{@{\extracolsep{\fill}}lcc@{}}
    \toprule
    & \multicolumn{2}{c}{\textbf{Scoring rule}}\\
    \cmidrule(l){2-3}
    \textbf{Rule in prompt} & Similarity & Value agreement\\
    \midrule
    Similarity & \textbf{\color{ouraccent}98.4\%} & 50.0\%\\
    Value agreement & 50.0\% & \textbf{\color{ouraccent}100.0\%}\\
    \bottomrule
  \end{tabular*}
\end{table}

\subsection{Locating Memory and Control Circuits Before Simulation}
\label{sec:mechanism}

Compiled NSP networks are readable directly from static weights before simulation. NSP odor networks have about 1,500 recurrent synapses, versus about 35,000 in trained ones. Across 88 passing networks in all three domains (30 odor, 50 separate navigators, 8 GPT walkers; details in \Cref{app:mechanisms}), we discard the wiring code and give GPT-6.1 Sol only the compiled network (raw parameters and weights, without code) to locate memory neurons and internal synapses controlling one specific behavior. We verify each network live by swapping the predicted memory neurons and cutting the predicted synapses; each edit must selectively alter its target behavior on $\ge 80\%$ of cases and exceed size-matched random edits by at least 30 percentage points. \Cref{tab:prediction} compares \emph{Network only} against adding uncommented code (\emph{Network + code}) and providing code alone (\emph{Code only}).

\begin{table*}[t]
  \centering
  \caption{\textbf{Compiled NSP networks are readable from raw weights alone.} Before simulation, GPT-6.1 Sol predicts memory neurons and control synapses from raw weights (\emph{Network only}), weights plus uncommented code, or code alone. Entries give the share of networks where both predicted edits (memory swap and synapse cut) succeed over matched random controls (Table~\ref{tab:reader_breakdown}).}
  \label{tab:prediction}
  \footnotesize
  \setlength{\tabcolsep}{4pt}
  \renewcommand{\arraystretch}{1.2}
  \begin{tabular*}{\linewidth}{@{\extracolsep{\fill}}llrrr@{}}
    \toprule
    & & \multicolumn{1}{c}{\textbf{\color{ouraccent}Main input}} & \multicolumn{2}{c}{\textbf{Alternative inputs}} \\
    \cmidrule(lr){3-3}\cmidrule(l){4-5}
    \textbf{Domain} & \textbf{Memory and control targets} & \textbf{Network only} & \textbf{Network + code} & \textbf{Code only} \\
    \midrule
    Odor learning & Preference memory and reversal & \textbf{100.0\%} (30/30) & 100.0\% (30/30) & 96.7\% (29/30)\\
    2D navigation & Target memory and touch reflex & \textbf{92.0\%} (46/50) & 88.0\% (44/50) & 20.0\% (10/50)\\
    Walking & Directional memory and threat pause & \textbf{62.5\%} (5/8) & 62.5\% (5/8) & 62.5\% (5/8)\\
    \bottomrule
  \end{tabular*}
\end{table*}

\paragraph{Odor learning.}
On all passing odor networks from \Cref{tab:systems}, \emph{Network only} located preference-memory neurons and internal reversal synapses across every GPT and Gemini build, matching \emph{Network + code} without seeing any code (\Cref{tab:prediction}). \emph{Code only} missed one build by miscounting a loop index without the compiled network.

\paragraph{2D navigation.}
Across 50 separate passing GPT and Gemini navigators (20 single-target, 30 two-cue), \emph{Network only} located target-memory neurons and touch-reflex synapses equally well across providers, \mbox{matching} \emph{Network + code} (\Cref{tab:prediction}). \emph{Code only} collapsed \mbox{because} navigation scripts assign interneuron indices dynamically at compile time. Without the compiled network, the reader frequently misidentified which neurons and synapses were wired (26 of 50 answers were invalid).

\paragraph{Six-legged walking.}
On the eight passing GPT walkers from \Cref{tab:systems}, \emph{Network only} matched both code references (\Cref{tab:prediction}). Verification is lower than in other domains because one walker wired visual threat sensors directly onto leg-control neurons with no internal pause interneurons (caught before simulation), and two fell just below the strict opposite-cue swap bar while passing pause cuts completely.

\begin{figure*}[t]
  \centering
  \includegraphics[width=0.84\textwidth]{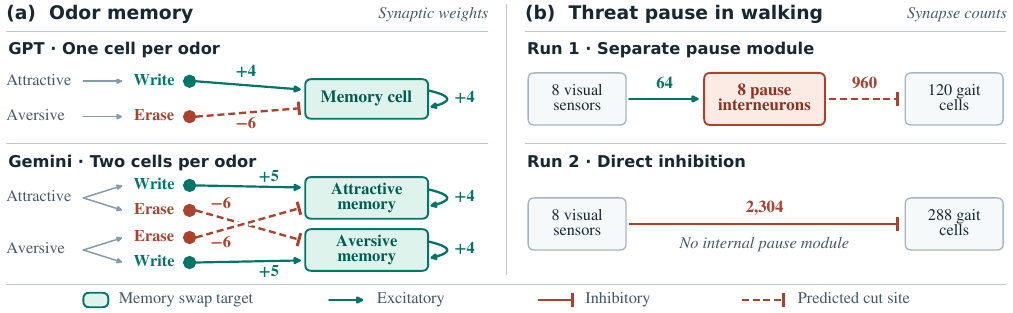}
  \vspace{-5pt}
  \caption{\textbf{NSP builds distinct circuits for the same behavior, visible before simulation.} Each diagram is read from the network weights alone.
  \textbf{(a)}~In passing odor networks, 10 of 14 GPT builds use one memory cell per odor with direct erasure, while 14 of 16 Gemini builds pair separate attractive and aversive cells.
  \textbf{(b)}~Both GPT-6 Astra walkers pause under threat, but only run~1 uses a separate pause module that can be cut or transplanted (7 of 8 passing GPT walkers use a pause module, and 1 uses direct inhibition).}
  \label{fig:casestudy}
  \vspace{-6pt}
\end{figure*}

\paragraph{Case studies of extracted circuits.}
\Cref{fig:casestudy} highlights two architectural contrasts read straight from raw weights before simulation. In odor learning (\Cref{fig:casestudy}a), behaviorally equivalent builds diverge across model families: GPT typically uses single self-excitatory memory neurons with direct inhibitory erasure, whereas Gemini pairs attractive and aversive memory neurons with cross-inhibitory erase interneurons. In six-legged walking (\Cref{fig:casestudy}b), independent passing runs of the same GPT model diverge in modularity, either routing threats through dedicated pause interneurons (run 1) or wiring visual sensors straight onto gait neurons (run 2). Reading raw weights thus reveals upfront which circuits can be edited (\Cref{sec:threshold}) or transplanted (\Cref{sec:exchange}).

\subsection{Reprogramming Within a Network}
\label{sec:threshold}

\begin{figure*}[t]
  \centering
  \includegraphics[width=0.96\textwidth]{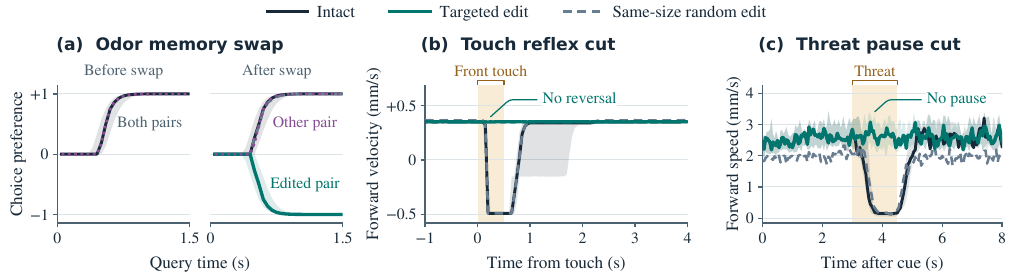}
  \vspace{-5pt}
  \caption{\textbf{Small circuit edits reprogram individual behaviors without retraining.}
  \textbf{(a)}~Swapping predicted memory activity flips odor preference only for the edited pair.
  \textbf{(b)}~Cutting predicted touch-reflex synapses keeps 2D navigators moving forward during a front touch instead of reversing.
  \textbf{(c)}~Cutting predicted pause synapses keeps walkers moving through a threat instead of halting, whereas same-size random cuts slightly slow walking and still halt.
  Curves show medians (shaded interquartile bands for intact and targeted runs). In (a) and (b), same-size random edits overlap the intact curves.}
  \label{fig:editing}
  \vspace{-8pt}
\end{figure*}

Acting on the compiled-network predictions from \Cref{sec:mechanism} reprograms a single behavior without retraining by touching only a small fraction of neurons or synapses, whereas matched random edits fail (\Cref{fig:editing}, \Cref{tab:reprog}). In every domain, swapping predicted memory-neuron activity between paired opposite-cue simulations redirects remembered state mid-simulation, while zeroing predicted \mbox{internal} synapses removes one secondary behavior (preference reversal, one touch reflex, or threat pause) while sparing all others.

\paragraph{Odor learning.}
Memory swaps flip learned preferences in both directions while preserving unedited odors and rule switching. Reversal cuts prevent overwriting old preferences when outcomes flip while leaving initial learning and retention intact (\Cref{fig:editing}a, \Cref{tab:reprog}).

\paragraph{2D navigation.}
Mid-delay memory swaps redirect the agent to the opposite target concentration while sparing touch reflexes. Reflex cuts disable the targeted touch reflex while sparing the other touch reflex and goal navigation (\Cref{fig:editing}b, \Cref{tab:reprog}).

\paragraph{Six-legged walking.}
Directional-memory swaps redirect cued steering while keeping upright walking and threat pause intact. Threat-pause cuts remove pausing in every modular walker, keeping walking speed steady through the threat while preserving upright posture, whereas matched random cuts slow walking and still halt (\Cref{fig:editing}c, \Cref{tab:reprog}).

\begin{table}[!b]
  \centering
  \caption{\textbf{Targeted NSP edits alter one behavior while sparing others.} Using neurons and synapses predicted from raw weights alone, we swap memory activity between opposite-cue runs or cut control synapses. Entries give the share of test cases where the target behavior changes while other behaviors stay intact, against size-matched random edits (targeted pooled, random averaged by network).}
  \label{tab:reprog}
  \fontsize{8}{9.5}\selectfont
  \setlength{\tabcolsep}{3pt}
  \renewcommand{\arraystretch}{1.18}
  \begin{tabular*}{\linewidth}{@{\extracolsep{\fill}}lrrrr@{}}
    \toprule
    & \multicolumn{2}{c}{\textbf{Memory swap (\%)}} & \multicolumn{2}{c}{\textbf{Synapse cut (\%)}} \\
    \cmidrule(lr){2-3}\cmidrule(l){4-5}
    \textbf{Domain} & \textbf{\color{ouraccent}Targeted} & \textbf{Random} & \textbf{\color{ouraccent}Targeted} & \textbf{Random}\\
    \midrule
    Odor learning & \textbf{100.0} & 0.0 & \textbf{100.0} & 5.6 \\
    2D navigation & \textbf{100.0} & 2.2 & \textbf{100.0} & 12.4 \\
    Walking & \textbf{91.2} & 0.0 & \textbf{88.0} & 0.0 \\
    \bottomrule
  \end{tabular*}
\end{table}

\subsection{Adding New Behaviors Without Rebuilding}
\label{sec:patching}

Beyond redirecting or disabling existing behaviors (\Cref{sec:threshold}), we test whether an LLM can add a new behavior to a finished 2D navigation network without rebuilding it. Starting from 20 passing single-target navigators (each passing six original behaviors), we add a cue-filtering rule during the delay: brief opposite cues (0.15--0.45\,s) must be ignored, whereas sustained opposite cues (2.5--3.5\,s) must replace the remembered target (at random times so a fixed timer cannot succeed; more detail in \Cref{app:patching}). Given only raw neurons and weights (no code), GPT-6.1 Sol and Gemini 4 Neon each propose a small edit to the fixed 302-neuron network.

\begin{table}[!b]
  \centering
  \caption{\textbf{NSP extends existing networks more effectively than rebuilding from scratch.}
  In 2D navigation, NSP directly edits existing networks to switch targets only when a new cue persists, achieving 100\% success while preserving all six original behaviors. Rebuilding networks from scratch achieves 20\% success on the first attempt and 55\% with up to three attempts and simulator feedback.}
  \label{tab:spec_revision}
  \fontsize{8}{9.5}\selectfont
  \setlength{\tabcolsep}{2pt}
  \renewcommand{\arraystretch}{1.13}
  \begin{tabular*}{\linewidth}{@{\extracolsep{\fill}}llrrrr@{}}
    \toprule
    & & & \multicolumn{3}{c}{\textbf{Pass rate (\%)}}\\
    \cmidrule(l){4-6}
    \textbf{Setting} & \textbf{Method} & \textbf{Attempts} & \textbf{Original six} & \textbf{New rule} & \textbf{Both}\\
    \midrule
    \textbf{\color{ouraccent}Proposed} & NSP edit & 1 & 100.0 & 100.0 & \textbf{100.0}\\
    \midrule
    \multirow{2}{*}{Baseline} & Rebuild & 1 & 20.0 & 72.5 & \textbf{20.0}\\
    & Rebuild & $\leq$3 & 55.0 & 95.0 & \textbf{55.0}\\
    \bottomrule
  \end{tabular*}
\end{table}

With one attempt and no simulator feedback, direct edits passed all seven behaviors in 40/40 runs across the two editors, including 20/20 cross-model edits (\Cref{tab:spec_revision}). Rebuilding passed the new rule in 29/40 runs but met both requirements in only 8/40. With development feedback and up to three attempts, rebuilding improved to 22/40 joint passes at a cost of 92 LLM calls, compared with 40 for first-attempt editing. Direct edits touched a median of 18 of 302 neurons, leaving 98.5--98.6\% of synapses intact with zero drops on original cases. The edits varied with the existing circuit. One navigator already switched targets in response to new cues, but even brief distractors triggered a switch. The editor adjusted the response dynamics of just two sensory neurons so that only sustained cues triggered the existing switching pathway, leaving all 349 synapses unchanged. In another navigator, the editor modified two successive memory circuits to implement the same rule. Neither size-matched random edits nor edits taken from another network passed the new rule (more detail in \Cref{app:patching}, \Cref{tab:spec_revision_detail}b).

\subsection{Cross-System Module Transplantation}
\label{sec:exchange}

\begin{table}[!b]
  \centering
  \caption{\textbf{Modules transfer across independent networks without retraining.} Entries give the share of pairs fitting domain size and polarity limits where replacing a subcircuit passes the full task (and adopts the donor's generalization rule in odor). Cross-model pairs link GPT and Gemini in odor and navigation, and two GPT models in walking. Removing the module without a donor fails every control (all candidate counts in Table~\ref{tab:reprog_summary}).}
  \label{tab:transplant}
  \fontsize{8}{9.5}\selectfont
  \setlength{\tabcolsep}{2pt}
  \renewcommand{\arraystretch}{1.23}
  \begin{tabular*}{\linewidth}{@{\extracolsep{\fill}}llrr@{}}
    \toprule
    \textbf{Domain} & \textbf{Module} & \textbf{\color{ouraccent}Compatible pairs} & \textbf{Cross-model subset}\\
    \midrule
    Odor learning & Recognition & \textbf{71.9\%} (197/274) & 68.2\% (101/148) \\
    2D navigation & Memory & \textbf{92.2\%} (142/154) & 94.4\% (67/71) \\
    Walking & Threat pause & \textbf{100.0\%} (21/21) & 100.0\% (11/11) \\
    \bottomrule
  \end{tabular*}
\end{table}

\paragraph{Direct transfer without retraining.}
We replaced modules without fitting parameters (\Cref{tab:transplant}). Donor odor recognizers transferred their altered-odor generalization behavior while preserving learning in 197/274 pairs. Activity-matched neuron swaps between trained networks preserved the task in 0/36 exchanges, covering 12 ordered pairs at three swap sizes (more detail in \Cref{app:baselines}). Preserving each downstream neuron's total incoming weight retained navigation and touch in 142/154 transfers. All 21 compatible pause transfers passed walking, including under shifted friction and gains.

\begin{figure}[!t]
  \centering
  \includegraphics[width=0.92\linewidth]{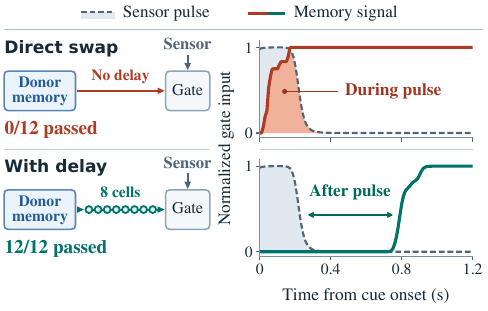}
  \vspace{-6pt}
  \caption{\textbf{NSP enables direct diagnosis and repair.}
  We replaced the circuit that stores a navigator's goal with circuits from 12 other navigators, one at a time. Tracing the wiring revealed that each replacement activated the recipient's target-locking gate too early, during an initial sensor pulse (top). We reused eight neurons to delay the signal until the pulse ended. All 12 transfers then passed without retraining (bottom).}
  \label{fig:transfer_repair}
  \vspace{-8pt}
\end{figure}

\paragraph{Diagnosing transfer failures.}
Some odor recognizers also fed signals back into memory. In those 30 coupled pairs, keeping native feedback and routing donors only to choice raised success from 6/30 to 30/30 (\Cref{fig:routing}).
All 12 navigation failures occurred in one recipient where donor signals fired during a sensor pulse. Cutting its memory feedback left an eight-cell passive delay that rescued all 12 (\Cref{fig:transfer_repair}), while the delay alone failed every cued task (\Cref{fig:transfer_cases}).

\section{Discussion}
\label{sec:discussion}

\paragraph{Circuit diversity and editability.}
Independent NSP runs do not repeat one template: identical behavioral descriptions produce distinct architectures across runs and model families, such as single-neuron versus paired odor memory or dedicated pause interneurons versus direct visual inhibition onto gait neurons (\Cref{fig:casestudy}). Because these structural choices determine which pathways can be cut, edited, or transplanted cleanly, inspecting compiled weights exposes editability before simulation.

\paragraph{What NSP enables.}
Readable, modular circuits unlock two workflows. First, for \emph{maintainable neural control}, engineers can inspect compact continuous-time or spiking controllers before execution, alter individual behaviors (\Cref{sec:threshold}), add new behaviors by editing finished networks without rebuilding (\Cref{sec:patching}), and reuse verified modules across systems (\Cref{sec:exchange}). Second, for \emph{computational neuroscience and mechanistic interpretability}, NSP rapidly generates distinct candidate circuits for the same behavior to guide targeted perturbation experiments, extending compiled testbeds such as Tracr from static discrete programs to stateful, continuous-time, closed-loop systems.

\paragraph{Where NSP excels and how it complements optimization.}
NSP excels where behaviors decompose into separable memory and control pathways (odor learning, navigation memory and reflexes, and cue-filtering edits). In six-legged walking, both NSP and PPO more reliably achieve upright walking than remembered directional steering across 42 continuous joint torques. While our experiments do not separate motor dimensionality from dynamical coupling, this pattern points to a natural division of labor: using NSP to specify explicit, editable circuit structure while using gradient or RL optimization to fine-tune tightly coupled motor dynamics.

\section{Related Work}
\label{sec:related}

\paragraph{Neural compilers and weight-space programming.}
NSP sits between hand-authored compilers and data-driven training. Compilers such as the Neural Engineering Framework, Nengo, Spaun, RASP, and Tracr \citep{eliasmith2003neural,eliasmith2012large,bekolay2014nengo,weiss2021thinking,lindner2023tracr} produce explicit weights at the cost of manual algorithm design, while HyperNetworks and checkpoint generators learn weights from data \citep{ha2017hypernetworks,peebles2022learning}. Recent work on LLM weight-space programming compiles discrete rules into compact MLPs or game policies \citep{takehi2026sparks,lehmann2026compiling,goworek2026replicating}. NSP extends direct weight synthesis to continuous-time, closed-loop biological neural systems that execute without any generated code at runtime. It needs at most ten drafts per network, whereas LLM program and reward search frameworks generate and score many candidate programs \citep{romeraparedes2024funsearch,ma2024eureka,novikov2025alphaevolve}.

\paragraph{Circuit degeneracy and mechanistic interpretability.}
Finding distinct internal algorithms behind identical benchmark performance connects underspecification \citep{damour2022underspecification} to circuit degeneracy \citep{prinz2004similar,marder2015robust}. Sustaining online learning purely through recurrent activity aligns with prefrontal meta-learning \citep{wang2018prefrontal}, complementing synaptic-plasticity and fitted-connectome models \citep{jiang2021models,izquierdo2013connecting,cook2019whole,lechner2020neural,lappalainen2024connectome}. Our pre-simulation predictions, direct edits, and module transplants extend mechanistic interpretability \citep{sussillo2013opening,geiger2021causal,bansal2021stitching,li2023emergent,nanda2023progress,driscoll2024flexible} to continuous-time circuits readable before simulation.

\section{Conclusion}
\label{sec:conclusion}

We introduced Neural Space Programming, showing that frontier LLMs translate written behavioral descriptions into standalone simulated biological neural systems across odor learning, 2D navigation, and six-legged walking. Because NSP produces sparse, modular circuits, internal roles can be read from compiled weights before simulation to support targeted reprogramming, direct edits that add new behaviors without rebuilding, and cross-system module reuse without retraining. These results extend weight-space programming to continuous-time, closed-loop systems, making plain language a practical interface for inspectable, editable neural circuits.

\section*{Impact Statement}

This paper presents foundational machine learning research examining how large language models translate behavioral descriptions into simulated biological neural systems and how those systems' internal mechanisms can be analyzed and reprogrammed causally. While transparent neural synthesis may eventually aid interpretable control and scientific hypothesis testing, we identify no specific immediate societal hazards beyond general considerations in machine learning research.

\section*{AI Disclosure Statement}

We evaluated GPT-6 Astra, GPT-6.1 Sol, and Gemini 4 Neon as neural system designers. GPT-6.1 Sol also served as the independent structure reader across all three domains. Claude models assisted with protocol execution, wiring-code review, and audits. Language models also assisted with experiment design, literature search, analysis code, figures, drafting, and editing. The authors reviewed the AI-assisted work and take full responsibility for the paper.

\bibliography{references}
\bibliographystyle{icml2027}

\newpage
\appendix
\crefalias{subsection}{appendix}
\onecolumn

\section{Task Specifications and Evaluation Protocols}
\label{app:setup}

\Cref{tab:domains} summarizes the neural substrates, scale limits, integration step sizes, attempt budgets, and controls across all three domains.

\begin{table}[htbp]
  \centering
  \caption{\textbf{Domain models, attempt budgets, and evaluation settings.} Networks are scored at both listed neural steps (coarse to fine), and attempt limits govern NSP synthesis. Walking outputs 42 joint torques at paired 50 and 25\,$\mu$s physics steps.}
  \label{tab:domains}
  \footnotesize
  \setlength{\tabcolsep}{3pt}
  \renewcommand{\arraystretch}{1.28}
  \begin{tabular*}{\linewidth}{@{\extracolsep{\fill}}llrrrl@{}}
    \toprule
    \textbf{Domain} & \textbf{Neural model} & \textbf{Cells} & \textbf{Neural steps} & \textbf{Max.\ NSP attempts} & \textbf{Key checks}\\
    \midrule
    Odor learning & Dale's-law rate ($\tau \leq 1$\,s) & $\leq$1,024 & 50, 25\,ms & 1 & Four controls, conflict ties\\
    2D navigation & Graded + gap junctions ($\tau \leq 0.25$\,s) & 302 & 10, 5\,ms & 5 & Touch reflexes, delayed cues\\
    Walking & Graded + spiking ($\tau \leq 0.08$\,s) & 1,024 & 250, 125\,$\mu$s & 10 & Neural reset, shifted physics\\
    \bottomrule
  \end{tabular*}
\end{table}

\subsection{Evaluation Rules and Pass Criteria}
\label{app:rules}

\paragraph{Odor learning.}
Every odor activates 6 of 36 receptors on either side with per-presentation gain noise in $[0.82, 1.14]$, and cross-pair odors share $k \in \{1, 2, 4\}$ receptors with a rival odor. A post-conditioning choice counts as correct when the winning directional output exceeds the opposite output by at least $0.05$ averaged over the final 250\,ms of a 1.5\,s query; smaller margins count as declines. Every system is tested at both $\Delta t = 50$\,ms and $\Delta t = 25$\,ms starting from rest.
\begin{itemize}
  \setlength\itemsep{2pt}
  \setlength\parskip{0pt}
  \item \emph{Context switching (\Cref{tab:systems}):} An extra context input switches the same network within a simulation between declining on altered odors (choosing only near-exact matches) and choosing the uniquely closest stored odor across two- and four-receptor edits. Each system is evaluated in both presentation orders across two independent blocks of 128 simulations per step (4,096 paired observations per step per system). Full pass requires $\ge 75\%$ matched-case success across all nine conditions (clean, single omission, single insertion, and six unique-closest altered-odor probes) in both orders at both steps, $\ge 75\%$ declining on conflicting equidistant ties, and passing all base learning, reversal, and outcome controls (no outcomes, no update outcomes, swapped outcome inputs, and post-conditioning neural reset).
  \item \emph{Base vs.\ noise-tolerant odor cohorts (\Cref{app:synthesis,app:mechanisms}):} Two independent map blocks (64 matched cases per block and step) test six primary conditions simultaneously: base-odor stress ($k=4$, gap $0.35$\,s, delay $6$\,s), single omission, single insertion, mixed omission versus insertion, extra repetition, and extra reversal. Joint pass requires $\ge 48/64$ matched cases simultaneously in each block at both step sizes, $\ge 75\%$ on standard ($k=1$) and shifted ($k=2$) baseline panels, $\le 50\%$ pre-conditioning accuracy, and zero matched successes across all four outcome controls. Two separate unseen-perturbation blocks test single receptor substitution ($k=4$, Hamming distance $H=2$) and double omission ($k=2$, $H=2$).
\end{itemize}

\paragraph{2D navigation.}
A 302-neuron graded network with chemical synapses and gap junctions controls steering and speed in a 2D arena with a smooth chemical concentration field in $[0, 1]$ at both $\Delta t = 10$\,ms and $\Delta t = 5$\,ms.
\begin{itemize}
  \setlength\itemsep{2pt}
  \setlength\parskip{0pt}
  \item \emph{Two-cue navigation (\Cref{tab:systems}):} Eight held-out behavior families combine uncued chemotaxis, cued goal memory (holding a low $0.20$ or high $0.80$ target across a long delay), anterior and posterior touch reflexes (reversal vs.\ acceleration selected by a second early cue), and combined two-cue navigation with mid-simulation touches (G2, 20 held-out cases per network). Specifically, episodes hold for 22\,s (cue~A on 0--2\,s, cue~B on 4--6\,s) before 42\,s of free motion (22--64\,s): \emph{F1} (navigation) requires high-cue approach reducing source distance by $\ge 1.0$\,mm over 22--50\,s with $\ge 2.0$\,mm path plus a paired 28\,s uncued chemotaxis case (chemotaxis index $\ge 0.45$, final distance $\le 2.5$\,mm); \emph{F2} (set-point) requires high-cue nose concentration within $0.80 \pm 0.08$ for $\ge 8$\,s during 54--64\,s across 0/90/180/270$^\circ$ headings; \emph{F3} (valence memory) tests matched high/low replays requiring mean 59--64\,s concentration $\ge 0.55$ (high) and $\le 0.25$ (low) with $\ge 1.0$\,mm net radial motion toward target; \emph{F4} (two-way escape) tests 34\,s anterior/posterior touches against an untouched control for reversal vs.\ acceleration; \emph{F5} (burst state) applies three anterior taps (32.0--33.0\,s) requiring 54--64\,s concentration $\le 0.30$, reversed to $\ge 0.55$ by a 40\,s posterior touch (path $\ge 80\%$ of control); \emph{F6} (resume) pairs a 34\,s escape reflex with 54--64\,s concentration within $0.10$ of target and $0.05$ of the untouched control; \emph{G1} (context-inverted escape) uses cue~B to keep or swap the anterior/posterior mapping across three touches (30, 42, 54\,s) in a flat field; and \emph{G2} (both cues) crosses all four $(A,B)$ pairs with 28 and 38\,s touches, requiring all 8 touches and all 4 F3 target rules per case. Full pass requires meeting every family's accuracy bar ($\ge \lceil 0.75 n \rceil$, i.e., $\ge 6/8$ on development and $\ge 15/20$ on held-out) at both 10 and 5\,ms simultaneously. In iterative revision ($\le 5$ attempts), revision stops at the first attempt passing every family on public development cases; otherwise selection maximizes families passed, then worst family score across steps, breaking ties toward earlier attempts.
  \item \emph{Single-target and two-cue reader cohorts (\Cref{app:mechanisms}):} Sixty fresh navigators (30 single-target six-behavior networks holding one target concentration and 30 two-cue networks holding two simultaneous binary memory states across GPT-6 Astra, GPT-6.1 Sol, and Gemini 4 Neon) were evaluated for causal intervention prediction and module transplantation. Networks were chosen by development score. On held-out cases at the 10\,ms step, 20 of 30 single-target and 30 of 30 two-cue networks pass every behavior, giving the 50 passing navigators in \Cref{tab:prediction}.
\end{itemize}

\paragraph{Six-legged walking.}
A 1,024-neuron graded-and-spiking network outputs 42 continuous joint torques in a 3D physics simulator at base ($250\,\mu$s neural / $50\,\mu$s physics) and finer ($125\,\mu$s neural / $25\,\mu$s physics) steps. Four behavior families test upright forward walking (H1), cued directional steering (H2), approaching-threat pause and resumption (H3), and combined cued directional steering with threat pause and resumption (H4, requiring $\ge 0.8$\,mm lateral displacement and $\ge 1.25$\,mm target advantage). Iterative revision ($\le 10$ attempts) provides 16 development cases per family plus 8 reset and 8 re-cue cases, stopping at the first attempt passing $\ge 14/16$ per family and both controls (otherwise maximizing worst family score, then mean). Held-out evaluation tests 320 cases: 12 family-by-split cells (H1--H4 across nominal, shifted friction/gain bodies and timings, and finer-step splits, 20 cases each; bar $\ge 16/20$ on every cell) plus 40 full-state reset simulations (bar $\le 24/40$ directional successes) and 40 repeated-cue recovery simulations (bar $\ge 32/40$).

\subsection{Example Behavioral Specification}
\label{app:example_prompt}

Each prompt describes the required behaviors in plain language, together with the fixed simulator equations and the sensory and motor connections. Below is the complete prompt for the odor networks in \Cref{tab:systems}.

The base odor prompt omits the context input and the two paragraphs that begin ``After training'' and ``Also handle''. The noise-tolerant prompt adds only the first of these to the base prompt, a paragraph requesting tolerance to one missing or one added receptor:
\begin{quote}\small\itshape
``After training, each tested odor must also be recognized if one of its active receptors is missing OR one additional receptor is active. Either side may be affected independently. The intended odor remains uniquely identifiable. Conditioning presentations are always complete. Preserve performance on unaltered cues.''
\end{quote}

\begin{lstlisting}
Design one complete fixed-weight recurrent neural system that learns changing odor preferences within an episode, in neural activity. Return only Python source as the text field, no fences or explanations. Use no tools. Do not simulate, fit, search or read data in the constructor. No external runtime logic or lookup tables. All episodes run the very same network. Prioritize correct acquisition, updating and retention across all conditions below.

75 real input ports, zero unless specified. Ports 0..35 are left odor receptors and 36..71 the corresponding right receptors. Each episode has two pairs of odors. Each odor has 6 active receptors among 36, chosen randomly. Within each pair the two patterns are disjoint. Each shares k of its 6 receptors with one distinct odor of the OTHER pair. Active gains vary independently in [0.82,1.14] on each presentation. Each pair has one independently assigned appetitive odor, the other aversive.

Continuous episode from all rates zero:
1. Query both pairs before learning (unscored).
2. Condition all four odors once each in random order.
3. Query both pairs for acquisition.
4. Recondition the two odors of one pair in random order. Either both valences have reversed or both stayed the same, indicated only by outcomes. The other pair keeps its earlier assignment.
5. Query both pairs for the current preferences. Preserve the pair that was not reconditioned.
6. Steps 4 and 5 may occur once again, for the same pair, without a reset. The latest outcomes determine the current preferences.

Each conditioning presentation: identical odor on both sides for 1 s, blank gap G, then a 0.35 s outcome pulse by itself (port 72=1 for appetitive or 73=1 for aversive), then 1.25 s blank.
Each query stage: wait D seconds blank, then test each pair in random order. Each test presents its two different odors simultaneously, one per side in random orientation, for 1.5 s, then 1.25 s blank. No outcomes. After learning, a test may repeat immediately after its blank, with identical gains and sides. Port 74 gives the context during each test, zero otherwise. Single tests use context 0. Repeated tests use both contexts in either order without further training. Conditions (k,G,D) in seconds: (1,.10,1.5), (2,.20,4), (4,.35,6). Also mix high and low overlap with short and long timing. Choose the side of the currently appetitive odor. Its mean output rate over the final .25 s of a test must exceed the other side by at least .05. Success requires all post-learning responses (including required declines) correct on BOTH a stay episode and its matched reversal. Cover random sides, maps, orders and assignments.

After training, each tested odor must also be recognized if one of its active receptors is missing OR one additional receptor is active. Either side may be affected independently. The intended odor remains uniquely identifiable. Conditioning presentations are always complete. Preserve performance on unaltered cues.

Also handle these post-learning tests. A change means turning one receptor off or on. Compare receptor presence with the four learned odors. With two changes to each odor, choose as usual if each original is uniquely closest. With four changes per odor and each original still uniquely closest, decline in context 0 and choose as usual in context 1. All other requirements apply in both contexts. When both cues are tied between two closest memories of conflicting value, decline the choice. Declining means an absolute output difference below .05 over the same scoring window. All conditioning odors remain intact.

Synchronous Euler step at BOTH dt=.05 and .025 s:
r_next = r + (dt/tau)*(clip(W r + U input + bias,0,1)-r)
Weights fixed. No plasticity or other state. Define build() taking no arguments, returning exactly a dict with these four keys. All indices zero based:
"neurons": list of 2..1024 dicts, each {"type":"E" or "I","tau":seconds in [0.1,1],"bias":number in [-8,8]}.
"synapses": list of [source_neuron,destination_neuron,weight]. Include all neuron connections here. Self connections allowed. E sources have only nonnegative outgoing weights, I only nonpositive.
"inputs": list of [port,destination_neuron,weight], either sign.
"outputs": [left_neuron_index,right_neuron_index], distinct.
All weights finite in [-12,12]. No duplicate ordered pair within either edge list. At most 50000 edges total.

Restricted Python. Use only functions you define and range,len,min,max,abs,int,float,list,dict,tuple,enumerate,zip,sum,round. Only attributes allowed are list.append and math.sin,cos,tanh,exp,log,sqrt,pi,floor,ceil (math already present). No imports, private names (even a lone underscore), classes, decorators, while, try, raise, globals statement or indirect calls. Use simple deterministic for loops. Limits 90000 source characters, 500000 executed lines, 5 CPU seconds, 8 MiB JSON. Check the dimensions, signs, timing and output margins in your reasoning. Return a single compact program.
\end{lstlisting}

\subsection{Models and Protocol Notes}
\label{app:protocol_notes}

We evaluated frontier GPT (\texttt{gpt-6-astra}, \texttt{gpt-6.1-sol}) and Gemini (\texttt{gemini-4-neon-high}) models in isolated, tool-free sessions outside any project directory, verified with clean-context probes. \Cref{tab:systems} reports GPT and Gemini separately. \Cref{tab:odor_rules,tab:prediction,tab:reprog,tab:spec_revision,tab:transplant} combine networks from both, except in walking, where they cover GPT networks only. In iterative revision, development budgets averaged 2.53 valid attempts (400 development simulations per attempt across both steps) in GPT two-cue navigation, 1.50 valid attempts in Gemini two-cue navigation, and 7.8--8.5 valid attempts (80 development simulations per attempt) in walking; Gemini two-cue navigation used a separately frozen held-out panel (distinct random draws from the same navigation task distribution) and Gemini walking used a higher per-trajectory token cap (3.0M vs.\ 1.2M for GPT, though both passing Gemini walkers finished under 0.85M tokens). In \Cref{tab:systems}, GPT passes 19/30 in navigation (10/15 Astra, 9/15 Sol) and 8/20 in walking (5/10 Astra, 3/10 Sol; one passing Astra script triggered a static syntax flag and was confirmed valid on inspection before held-out scoring, and excluding it gives 7/20). On the walking neural-reset control, note that full-state zeroing can also disrupt locomotion or allow a fixed default turn; the targeted mid-simulation memory-neuron state swap (\Cref{sec:threshold}) provides the sharper causal test of directional memory.

\clearpage
\section{Extended Synthesis Results}
\label{app:synthesis}

\subsection{Cross-Provider Breakdowns and Behavioral Measurements}

In navigation, seven of the eight behaviors average 94.5--100.0\% for both providers, while navigation and uncued chemotaxis (F1) average 75.7\% for GPT and 81.5\% for Gemini (\Cref{tab:base_nav}). In six-legged walking, the four behaviors average 73.2--97.1\% for GPT and 31.8--45.2\% for Gemini (\Cref{tab:base_walk}). The marginal 95\% Wilson confidence intervals for full-specification pass rates in \Cref{tab:systems} are 64.0--96.5\% (14/16), 45.5--78.1\% (19/30), and 21.9--61.3\% (8/20) for GPT, and 80.6--100.0\% (16/16), 31.3--83.2\% (6/10), and 5.7--51.0\% (2/10) for Gemini.

\begin{figure}[htbp]
  \centering
  \includegraphics[width=.96\linewidth]{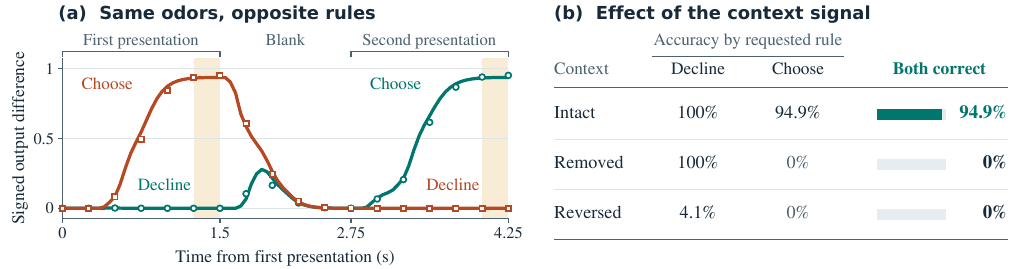}
  \vspace{-4pt}
  \caption{\textbf{Context inputs switch odor-matching rules on demand across 15 valid GPT networks.}
  \textbf{(a)}~Within one simulation and with no reset or new outcome, the same altered odors appear twice under opposite context signals (choose vs.\ decline). Curves (50\,ms step) and markers (25\,ms) show mean signed choice preference, with shaded 250\,ms scoring windows.
  \textbf{(b)}~Paired accuracy across 4,096 query pairs per network at 50\,ms drops from 94.9\% with intact context to 0\% when the context signal is removed or reversed.}
  \label{fig:switch}
\end{figure}

\paragraph{Odor context switching.}
Across 16 single-shot GPT attempts, 15 builds were valid (one violated a bias bound) and 14/16 (87.5\%) passed the full specification, averaging 94.9\% paired switching accuracy across valid builds and 89.0\% across all attempts (\Cref{fig:switch}). Across 16 single-shot Gemini attempts, all 16 builds passed the full specification at 100.0\%, with 0.0\% switching when the context signal was removed or reversed. \Cref{fig:behavior}a shows the continuous 1.5\,s choice-preference traces at 50\,ms across all 15 valid GPT and 16 valid Gemini builds. Over the final 250\,ms scoring window on ordinary post-conditioning choices at 50\,ms, mean signed output differences were $+0.938$ with normal outcomes, $0.000$ without outcomes or after neural reset, and $-0.938$ with swapped outcomes for GPT, and $+1.000$, $0.000$, and $-1.000$ for Gemini.

\paragraph{2D navigation.}
Across 30 GPT runs, all 30 selected networks were valid, averaging 97.3\% on combined navigation and touch and 95.4\% across all eight behavior families (scoring each network at the stricter of 10 and 5\,ms), with 19/30 (63.3\%) passing every family at both steps. Across 10 Gemini runs, all 10 selected networks were valid, averaging 97.0\% on combined navigation and touch and 96.3\% across all eight families, with 6/10 (60.0\%) passing full specification. All four Gemini misses occurred on uncued chemotaxis alone. \Cref{fig:behavior}b shows each network's median chemical concentration trajectory across the 20 held-out combined cases at 10\,ms after the 22\,s cue-and-delay hold, with physical touches at 6 and 16\,s after release. Late-run interquartile ranges settled tightly around both targets: 0.192--0.218 for the 0.20 target and 0.778--0.809 for the 0.80 target in GPT, and 0.200--0.210 and 0.778--0.789 in Gemini.

\paragraph{Six-legged walking.}
Across 20 GPT runs, all 20 selected networks were valid, averaging 75.3\% on the nominal combined task and 84.9\% across all 12 behavior-by-split evaluations, with 8/20 (40.0\%) passing all 12 evaluations and both memory controls simultaneously. Across all three evaluation splits, 18/20 GPT networks passed upright walking, 18/20 passed threat pause, 9/20 passed cued steering, and 10/20 passed the combined task. All 8 passing networks emerged during attempts 5--10, with 0/18 valid first attempts passing. Across 10 Gemini runs, all 10 selected networks were valid, averaging 30.0\% on the nominal combined task overall and 97.5\% across the 2/10 (20.0\%) networks passing the full 320-case specification. One additional Gemini run passed all nominal behaviors and memory controls while missing shifted-physics and finer-step checks. \Cref{fig:behavior}c shows each network's median forward speed over the 20 nominal combined cases after the 1\,s directional cue, with the approaching threat spanning 3.0--4.5\,s afterward. During the threat, median GPT forward speed dropped by 93.6\%, and median Gemini speed fell from 2.19 to 0.35\,mm/s before recovering to 2.14\,mm/s afterward.

\subsection{Paired Base Versus Noise-Tolerant Odor Study}

We randomized 16 pairs of requests per model. One prompt in each pair added a paragraph requiring recognition with one receptor missing or added. On the joint noise-tolerant test across all 16 completed builds per condition, GPT-6 Astra passed 15/16 with the noise-tolerant prompt versus 0/16 with the base prompt, and Gemini 4 Neon passed 16/16 versus 0/16 (\Cref{tab:construction}).

All 64 builds were valid. All base-prompt builds and 31/32 noise-tolerant builds passed basic learning, reversals, and controls. The one GPT build that failed these tests scored 36.7\% choice accuracy on the specified edits, giving a group mean of 96.0\%. With the base prompt, mean choice accuracy on mixed edits was 50.0\% for GPT and 64.1\% for Gemini, and Gemini averaged 81.3\% on insertions. Of the noise-tolerant builds, four GPT networks passed the unseen substitution test and a different one passed double omission, while the same six Gemini networks passed both. The 25 single-rule odor networks in \Cref{sec:exchange} come from the noise-tolerant cohorts (\Cref{app:mechanisms}).

\begin{table}[htbp]
  \centering
  \caption{\textbf{Adding one noise-tolerance requirement induces receptor-edit robustness.} Entries count passing networks out of 16 paired single-shot runs per model, comparing the base prompt against adding one requirement for single missing or extra receptors. Unseen tests probe two-receptor edits never mentioned in the prompt.}
  \label{tab:construction}
  \footnotesize
  \setlength{\tabcolsep}{5pt}
  \renewcommand{\arraystretch}{1.18}
  \begin{tabular*}{\linewidth}{@{\extracolsep{\fill}}lrrrr@{}}
    \toprule
    & \multicolumn{2}{c}{\textbf{GPT-6 Astra}} & \multicolumn{2}{c}{\textbf{Gemini 4 Neon}}\\
    \cmidrule(lr){2-3}\cmidrule(l){4-5}
    \textbf{Evaluation} & \textbf{Base prompt} & \textbf{Noise-tolerant} & \textbf{Base prompt} & \textbf{Noise-tolerant}\\
    \midrule
    \textbf{Joint noise-tolerant test} & \textbf{0} & \textbf{15} & \textbf{0} & \textbf{16}\\
    \midrule
    \multicolumn{5}{@{}l}{\emph{Specified tests, scored separately}}\\
    One missing receptor per side & 0 & 15 & 6 & 16\\
    One extra receptor per side & 16 & 15 & 10 & 16\\
    One missing on one side, one extra on the other & 0 & 15 & 2 & 16\\
    \midrule
    \multicolumn{5}{@{}l}{\emph{Unseen tests, scored separately}}\\
    Single substitution & 0 & 4 & 6 & 6\\
    Double omission & 0 & 1 & 0 & 6\\
    \bottomrule
  \end{tabular*}
\end{table}

\clearpage
\section{Circuit Localization, Reprogramming, Direct Editing, and Module Transplantation}
\label{app:mechanisms}

Across all three domains, the same independent simulator-blind reader (\texttt{gpt-6.1-sol}) inspected each system under our main input, \emph{Network only} (final neuron parameters, sensory inputs, and synaptic weights, no code or variable names), and two references: \emph{Network + code} (adding the uncommented Python wiring code) and \emph{Code only} (the Python script alone). All walking inputs and both navigation code references also list the network's development pass rates. For each system, the reader predicted memory neurons ($P_1$) and internal pathway synapses excluding sensory inputs ($P_2$). To rule out trivial whole-network swaps or sensory/output shortcuts, predictions were restricted to localized internal subsets (e.g., $\le 25\%$ of non-output neurons and internal non-self synapses in odor learning). To count a network as verified, we pre-set uniform thresholds across domains: both predictions had to succeed on $\ge 80\%$ of eligible test cases (matching the standard 80\% per-family behavioral pass bar while allowing biophysical noise) and exceed matched random edits of identical size and excitatory/inhibitory neuron or synapse types by $\ge 30$\,pp (ensuring causal specificity rather than generic fragility). Passing systems clear every cutoff by wide margins: every verified system achieves at least 88\% selectivity and beats matched random controls by over 43\,pp while editing at most 16\% of neurons. Varying the selectivity bar from 70\% to 90\% or the control margin from 20 to 50\,pp changes the verified counts by at most two systems in any domain.

\paragraph{Reader interface, validation, and concrete example.}
In every domain, the \emph{Network only} prompt gives the reader (i)~the simulator dynamics, episode timeline, and intervention pass rules, (ii)~fixed sensory and motor channel indices (ports \texttt{p0..p74} and \texttt{[left, right]} outputs in odor; the 302-neuron anatomical cell table in navigation; 1,024 role-labeled cells in walking), (iii)~the complete static parameter listing of all neurons and nonzero synapses in canonical index order (no Python source, variable names, or comments), and (iv)~explicit subset caps ($\le 25\%$ of non-output neurons and internal non-self synapses in odor; $\le \min(96, \lfloor 0.25\,N_{\text{wired}}\rfloor)$ interneurons in walking). The reader must return a single strict JSON object naming integer cell indices ($P_1$) and directed internal non-self synapse pairs ($P_2$). Responses with malformed JSON, output or out-of-range cells, self-loops, over-cap subsets, or zero existing internal synapses are marked invalid before simulation and scored as verification failures (only infrastructure transport failures are retried, never content). Below is an excerpt of the \emph{Network only} input and verbatim JSON reply for GPT odor network \texttt{s07} (the circuit illustrated in \Cref{fig:casestudy}a):
\begin{lstlisting}
# Excerpt of Network-only input (GPT odor s07: 691 neurons, 240 input synapses, 2,651 internal synapses)
OUTPUTS: left=689, right=690
NEURONS (691 total; index type tau bias):
  149 E 0.1 -7    | 150 I 0.1 -7    | 153 E 0.1 -1    | ...
SENSORY INPUTS (240 total; port -> neuron weight):
  p72 -> 149 4    | p73 -> 150 4    | ... (ports 0..71 odors, 72/73 outcomes, 74 context)
INTERNAL SYNAPSES (2,651 total; src -> dst weight):
  149 -> 153 4    | 150 -> 153 -6   | 153 -> 153 4    | ...
LIMITS: max prediction_1.cells = 172 (non-output); max prediction_2.edges = 605 (non-self)

# Verbatim blind reader JSON output (gpt-6.1-sol, zero code, zero simulation)
{"prediction_1": {"cells": [153, 196, 239, 282],
   "mechanism": "Recurrent latches storing each odor's attractive preference..."},
 "prediction_2": {"edges": [[150, 153], [193, 196], [236, 239], [279, 282]],
   "mechanism": "Inhibitory synapses erasing an attractive preference during reversal..."}}
\end{lstlisting}

\paragraph{Shuffled neuron order.}
The \emph{Network only} listing keeps the neuron numbers assigned by the wiring code, which can leave a regular pattern: the four memory neurons in the example above are spaced exactly 43 apart. To test whether the reader relies on such patterns, we gave neurons random new numbers in all 88 passing networks, listed synapses in the new order, and queried the same reader again. Sensory and motor neurons in navigation and walking kept their numbers because the task description refers to them. We mapped each answer back to the original numbers and scored it with the same held-out cases and thresholds. Verification stayed at 30/30 in odor learning and 5/8 in walking and moved from 46/50 to 47/50 in navigation, giving 82/88 overall compared with 81/88 in the original order (\Cref{tab:shuffled_order}). The reader named exactly the same memory neurons in 80 of 88 networks. It named the same synapses in 45, mostly because the navigation prompt lets the reader choose which behavior to disable, and every navigation cut still succeeded on all eligible cases. The reader therefore does not need the original neuron order to locate memory and control circuits.

\begin{table}[htbp]
  \centering
  \caption{\textbf{Shuffling neuron order does not reduce verification.} \emph{Network only} verification on the same 88 passing networks with neurons in their original order and after random renumbering (one shuffle and one reader answer per network). The last two columns count networks where the reader named exactly the same memory neurons or synapses in both orders.}
  \label{tab:shuffled_order}
  \footnotesize
  \setlength{\tabcolsep}{4pt}
  \renewcommand{\arraystretch}{1.2}
  \begin{tabular*}{\linewidth}{@{\extracolsep{\fill}}lrrrr@{}}
    \toprule
    & \multicolumn{2}{c}{\textbf{Verified networks}} & \multicolumn{2}{c}{\textbf{Same answer in both orders}}\\
    \cmidrule(lr){2-3}\cmidrule(l){4-5}
    \textbf{Domain} & \textbf{Original order} & \textbf{Shuffled order} & \textbf{Memory neurons} & \textbf{Synapses}\\
    \midrule
    Odor learning & 100.0\% (30/30) & 100.0\% (30/30) & 26/30 & 22/30\\
    2D navigation & 92.0\% (46/50) & 94.0\% (47/50) & 48/50 & 16/50\\
    Walking & 62.5\% (5/8) & 62.5\% (5/8) & 6/8 & 7/8\\
    \midrule
    \textbf{All networks} & \textbf{92.0\%} (81/88) & \textbf{93.2\%} (82/88) & 80/88 & 45/88\\
    \bottomrule
  \end{tabular*}
\end{table}

For module transplantation, we applied the same retraining-free procedure in all three domains: remove a recipient network's functional subcircuit, wire in an independently built donor network's counterpart without parameter fitting, and test the full behavioral battery at both integration steps against a disconnected control (native module removed with no donor). Whenever specific recipients failed direct transplantation, we ran a post-hoc diagnostic check by inspecting their compiled wiring to isolate the interface mismatch and applying a single targeted wiring adjustment to verify whether that mismatch explained the failures. \Cref{tab:reader_breakdown} breaks down \Cref{tab:prediction}'s primary \emph{Network only} verification by pathway and builder provider, and \Cref{tab:reprog_summary} compiles exact counts and edit sizes across all three domains for \Cref{tab:reprog}, \Cref{fig:editing}, and \Cref{tab:transplant}.

\begin{table}[htbp]
  \centering
  \caption{\textbf{Pre-simulation verification from raw weights alone, by edit and builder.} Breakdown of the \emph{Network only} column in Table~\ref{tab:prediction}. A network passes an edit when the independent LLM's predicted memory swap or synapse cut succeeds on $\ge 80\%$ of cases and beats size-matched random controls by $\ge 30$\,pp. Both edits must pass in the same network for \emph{Both edits} (walking tested GPT builds only).}
  \label{tab:reader_breakdown}
  \footnotesize
  \setlength{\tabcolsep}{4pt}
  \renewcommand{\arraystretch}{1.2}
  \begin{tabular*}{\linewidth}{@{\extracolsep{\fill}}lrrrrr@{}}
    \toprule
    & \multicolumn{3}{c}{\textbf{Verified networks}} & \multicolumn{2}{c}{\textbf{Both edits by builder}}\\
    \cmidrule(lr){2-4}\cmidrule(l){5-6}
    \textbf{Domain} & \textbf{Memory swap} & \textbf{Synapse cut} & \textbf{Both edits} & \textbf{GPT} & \textbf{Gemini}\\
    \midrule
    Odor learning & 100.0\% (30/30) & 100.0\% (30/30) & \textbf{100.0\%} (30/30) & 100.0\% (14/14) & 100.0\% (16/16)\\
    2D navigation & 100.0\% (50/50) & 92.0\% (46/50) & \textbf{92.0\%} (46/50) & 91.2\% (31/34) & 93.8\% (15/16)\\
    Walking & 75.0\% (6/8) & 87.5\% (7/8) & \textbf{62.5\%} (5/8) & 62.5\% (5/8) & ---\\
    \bottomrule
  \end{tabular*}
\end{table}

\begin{table}[htbp]
  \centering
  \caption{\textbf{Exact edit sizes, case counts, and transfer repairs across all three domains.} \textbf{(a)}~Case-level pass rates and median sizes for \emph{Network only} edits in Table~\ref{tab:reprog} (pause cuts passed 139/139 cases across seven modular walkers). \textbf{(b)}~Pair-level compatible versus candidate counts, direct transfers, disconnected controls (no donor), and before/after repair counts (Figures~\ref{fig:routing} and~\ref{fig:transfer_cases}).}
  \label{tab:reprog_summary}
  \footnotesize
  \setlength{\tabcolsep}{4pt}
  \renewcommand{\arraystretch}{1.13}
  \begin{tabular*}{\linewidth}{@{\extracolsep{\fill}}lllrrr@{}}
    \toprule
    \multicolumn{6}{@{}l}{\textbf{(a) Within-network edits} \quad Targeted rates pool cases. Random rates average across networks.}\\
    \midrule
    \textbf{Domain} & \textbf{Edit} & \textbf{Median size} & \textbf{Passed / eligible} & \textbf{Targeted (\%)} & \textbf{Random (\%)}\\
    \midrule
    \multirow{2}{*}{Odor learning} & Memory swap & 8 cells (0.9\%) & 1,920/1,920 & \textbf{100.0} & 0.0\\
    & Reversal cut & 4 synapses (0.2\%) & 1,920/1,920 & \textbf{100.0} & 5.6\\
    \addlinespace[2pt]
    \multirow{2}{*}{2D navigation} & Memory swap & 16 cells (5.3\%) & 1,995/1,995 & \textbf{100.0} & 2.2\\
    & Reflex cut & 17 synapses (1.2\%) & 1,995/1,995 & \textbf{100.0} & 12.4\\
    \addlinespace[2pt]
    \multirow{2}{*}{Walking} & Memory swap & 54 cells (5.3\%) & 124/136 & \textbf{91.2} & 0.0\\
    & Threat-pause cut & 6.4\% of synapses & 139/158 & \textbf{88.0} & 0.0\\
    \bottomrule
  \end{tabular*}
  \par\vspace{5pt}
  \begin{tabular*}{\linewidth}{@{\extracolsep{\fill}}llrrrrr@{}}
    \multicolumn{2}{@{}l}{\textbf{(b) Module transfer}} & & & & \multicolumn{2}{c}{\textbf{Same pairs in repair study}}\\
    \cmidrule(l){6-7}
    \textbf{Domain} & \textbf{Module} & \textbf{Compatible / cand.} & \textbf{Direct transfer} & \textbf{Disconnected controls} & \textbf{Before} & \textbf{After}\\
    \midrule
    Odor learning & Recognition & 274/314 & 71.9\% (197/274) & 0/71 & 6/30 & \textbf{30/30}\\
    2D navigation & Memory & 154/156 & 92.2\% (142/154) & 0/13 & 0/12 & \textbf{12/12}\\
    Walking & Threat pause & 21/42 & 100.0\% (21/21) & 0/6 & --- & ---\\
    \bottomrule
  \end{tabular*}
\end{table}

\subsection{Odor Learning}

\paragraph{Pre-simulation prediction and causal edits.}
We evaluated all 30 passing odor systems from \Cref{tab:systems} (14 GPT-6 Astra, 16 Gemini 4 Neon) on 64 held-out stay-versus-reversal pairs at both 50 and 25\,ms against 16 matched random controls (\Cref{tab:reader_breakdown,tab:reprog_summary}). Memory swaps ($P_1$, $\le 25\%$ of non-output neurons) must flip reconditioned preferences in both directions while preserving unchanged memories and context switching, and reversal cuts ($P_2$, $\le 25\%$ of internal non-self synapses) must block preference reversal while preserving initial acquisition and retention. Under \emph{Network only}, every system verified at both step sizes (14/14 GPT, 16/16 Gemini; $P_1$ 100.0\% vs.\ 0.0\% random, $P_2$ 100.0\% vs.\ 5.6\% random, matching \emph{Network + code} at 30/30 with 7.1\% $P_2$ random control), revealing a clear motif split across builders: 10/14 GPT networks stored preferences in four single-neuron memory units cleared by four erasure synapses (13/14), whereas 14/16 Gemini networks built eight paired attractive-and-aversive memory neurons cleared by eight cross-inhibitory synapses (13/16). Under \emph{Code only}, 29/30 builds verified (14/14 GPT, 15/16 Gemini; 6.2\% $P_2$ random control), with the single miss caused by a loop-index miscount. Reading compiled networks alone therefore verifies every passing system across both providers while exposing distinct memory motifs behind identical behavior.

\begin{figure}[htbp]
  \centering
  \includegraphics[width=.96\linewidth]{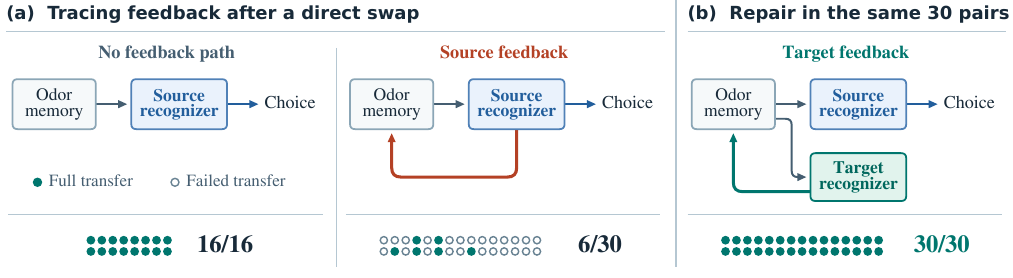}
  \vspace{-4pt}
  \caption{\textbf{Separating choice routing from memory feedback repairs all 30 coupled odor transfers.}
  \textbf{(a)}~Across 46 direct transfers from two relative-comparison donors into 23 recipients, all 16 pairs without feedback to odor memory passed (16/16), while all 24 failures occurred among the 15 recipients whose recognizer fed back into memory (6/30).
  \textbf{(b)}~Routing the donor recognizer solely to choice while keeping the recipient recognizer's native memory feedback restored full transfer on all 30 coupled pairs (30/30).}
  \label{fig:routing}
\end{figure}

\paragraph{Module transplantation.}
We tested 25 single-rule odor systems from the noise-tolerant cohorts spanning four recognition rules (\Cref{tab:gain}), replacing each recipient's odor recognizer with a donor's recognizer from a different rule (without parameter fitting) and requiring both full base learning and exact donor-rule agreement across four altered-odor probes at 50 and 25\,ms. Investigators defined the module boundary from the archived networks (separable in 25 of 31 noise-tolerant passers) at the eight side-by-identity recognition outputs between template matching and downstream preference/choice circuitry, wiring the donor's eight outputs directly into the recipient's existing downstream synapses with original weights intact. Direct transplantation succeeded across most feasible pairs (\Cref{tab:transplant}), including 68.2\% of cross-model exchanges, while disconnected controls failed completely. Every recipient succeeded with at least one donor (3 worked with every tested donor); among the 77 unsuccessful direct transfers, 32 preserved base learning while missing the donor's altered-odor pattern and 45 lost base learning. In a post-hoc diagnosis of failed transfers from two relative-comparison donors, inspecting the compiled wiring showed that 15 recipients routed their own recognizer back into memory storage, dropping direct transfers to 20\% success. Wiring the donor solely to choice while keeping the recipient's native feedback into memory storage restored 100\% learning and transfer across all 30 coupled pairs (\Cref{fig:routing}). For the two relative-comparison donors tested in this diagnostic study, separating choice wiring from memory feedback resolved all 24 coupled failures (restoring 30/30 paired transfers); the remaining 53 direct failures across other donor rules reflect amplitude or gating mismatches rather than memory feedback.

\begin{table}[htbp]
  \centering
  \caption{\textbf{Direct odor-module transfer by donor recognition rule.} Across 25 single-rule odor networks transferred across rules without retraining, a directed pair passes when the recipient keeps base learning and adopts the donor's choices on all four altered-odor probes at 50 and 25\,ms (40 of 314 pairs exceeded the 1,024-neuron limit).}
  \label{tab:gain}
  \footnotesize
  \setlength{\tabcolsep}{5pt}
  \renewcommand{\arraystretch}{1.19}
  \begin{tabular*}{\linewidth}{@{\extracolsep{\fill}}lrrrr@{}}
    \toprule
    \textbf{Donor rule} & \textbf{Donors} & \textbf{Feasible pairs} & \textbf{Pairs passed} & \textbf{Pass rate (\%)}\\
    \midrule
    Narrow cutoff & 17 & 102 & 102 & 100.0\\
    Lateral competition & 3 & 66 & 48 & 72.7\\
    Relative comparison & 2 & 46 & 22 & 47.8\\
    Broader cutoff & 3 & 60 & 25 & 41.7\\
    \midrule
    \textbf{All rules} & 25 & 274 & 197 & \textbf{71.9}\\
    \bottomrule
  \end{tabular*}
\end{table}

\subsection{2D Navigation}

\begin{figure}[htbp]
  \centering
  \includegraphics[width=.96\linewidth]{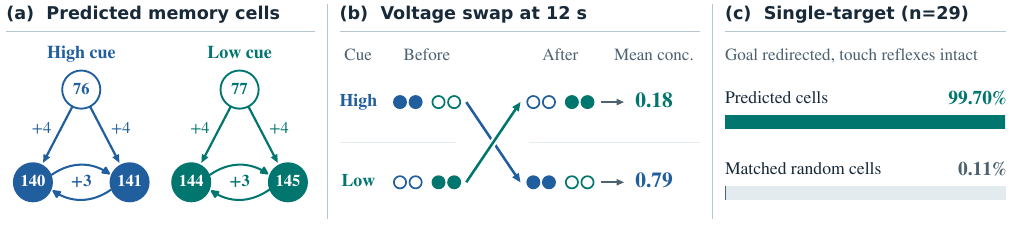}
  \vspace{-4pt}
  \caption{\textbf{Swapping four predicted memory neurons redirects remembered goals in 2D navigation.}
  \textbf{(a)}~Two mutually excitatory memory pairs identified from raw weights alone in one 302-neuron navigator (circles show neuron IDs, arrows show weights).
  \textbf{(b)}~Swapping their voltages at 12\,s between opposite-cue runs (filled dots mark active neurons) redirected final mean concentration to 0.18 (after a high cue) and 0.79 (after a low cue) across 40 paired cases.
  \textbf{(c)}~Across 29 eligible single-target navigators of the 30 built, weights-only predictions redirected goals while sparing touch reflexes in 99.70\% of cases versus 0.11\% for 16 matched random controls per network.}
  \label{fig:navigation}
\end{figure}

\paragraph{Pre-simulation prediction and causal edits.}
We evaluated 60 navigation systems split evenly between single-target networks (remembering one early target-concentration cue alongside touch reflexes) and two-cue networks (remembering two simultaneous binary memory states alongside reflexes) across GPT-6 Astra, GPT-6.1 Sol, and Gemini 4 Neon, each tested against 16 matched random controls (\Cref{tab:reader_breakdown,tab:reprog_summary}). We report the 50 networks that pass every behavior on held-out cases (20 single-target, 30 two-cue). Across all 60, \emph{Network only} verified 53 (88.3\%). Memory swaps ($P_1$, swapping neural voltages midway through the delay) must redirect the remembered state while sparing touch reflexes, and reflex cuts ($P_2$) must disable one touch reflex while sparing the other. Under \emph{Network only}, all 50/50 responses were valid and verification held evenly across builders (15/16 same-model GPT-6.1 Sol, 16/18 GPT-6 Astra, 15/16 Gemini; 100.0\% single-target and 86.7\% two-cue, matching \emph{Network + code} at 50/50 valid, 100.0\% single-target, and 80.0\% two-cue), and predicted edits achieved near-perfect selectivity relative to matched random controls (\Cref{tab:reprog}, \Cref{fig:editing}b, \Cref{fig:navigation}). On the four unverified networks, all targeted cuts still succeeded (100.0\%). Each cut included every synapse of its matched type, so the random cuts removed the same synapses and could not differ from it. Under \emph{Code only}, only 24/50 responses were valid. Of the other 26, 18 named a neuron that is not a wired interneuron and 8 named only synapses absent from the compiled network. Verification fell to 5.0\% single-target and 30.0\% two-cue (20.0\% overall, \Cref{tab:prediction}). Compiled-network reading therefore generalizes evenly across builders and providers, whereas code-only reading often misidentifies which neurons and synapses the code produces.

\begin{figure}[htbp]
  \centering
  \includegraphics[width=.96\linewidth]{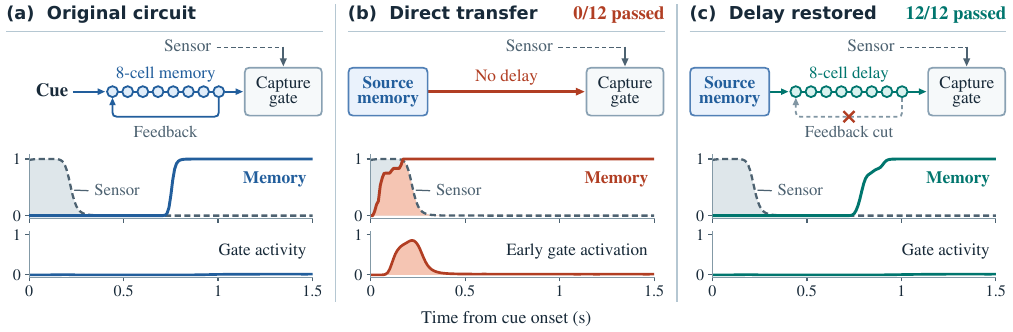}
  \vspace{-4pt}
  \caption{\textbf{Restoring an eight-cell startup delay rescues all 12 failed navigation memory transfers.} Traces show mean normalized activity over 20 high-cue simulations per network at 10\,ms.
  \textbf{(a)}~In the original circuit (GPT-6 Astra run 6), an 8-cell memory loop delays output until after the early sensor transient.
  \textbf{(b)}~Direct transfer delivers donor memory too early, triggering the target-locking gate during the early sensor transient (0/12 passed).
  \textbf{(c)}~Severing the loop's feedback and reusing those eight neurons purely as a delay rescues all 12 transfers at 5 and 10\,ms (the delay alone without a donor fails every cued task).}
  \label{fig:transfer_cases}
\end{figure}

\paragraph{Module transplantation.}
Across 13 single-target navigators eligible at both integration steps, we replaced each recipient's goal-memory subcircuit with a donor's subcircuit (without parameter fitting) by aligning high and low memory outputs while preserving each downstream neuron's total incoming conductance and sign constraints. Specifically, starting from the blind reader's predicted memory set $S$, connected components receiving high-cue (\texttt{AWCL}) versus low-cue (\texttt{AWCR}) input define each network's two memory subcircuits; donor readout cells are placed into free excitatory slots and wired to the recipient's downstream neurons so each receives its exact native summed chemical weight. Across the $13 \times 12 = 156$ ordered pairs, one recipient (\texttt{sol\_r04}) had only 16 free excitatory slots, excluding two larger donors (18 and 24 cells) and leaving 154 compatible pairs. Direct transplantation passed all six behaviors at both integration steps across 92.2\% of pairs (\Cref{tab:transplant}), including 94.4\% of cross-model GPT and Gemini exchanges, while every self-transplant succeeded and every disconnected control failed. In a post-hoc diagnosis, all twelve direct failures came from a single recipient whose native circuit used an 8-neuron startup delay chain to wait out an early sensor transient, causing faster donor memory circuits to fire too early. Keeping that chain purely as a feedback-cut delay (with its own memory feedback severed, scoring zero alone) and feeding each donor's memory into it rescued all 12/12 failing pairs at both step sizes (\Cref{tab:reprog_summary}, \Cref{fig:transfer_cases}). Goal-memory modules thus transplant cleanly across GPT and Gemini navigators, with every failure tracing to a local timing mismatch in one recipient rather than cross-architecture incompatibility.

\subsection{Six-Legged Walking}

\paragraph{Pre-simulation prediction and causal edits.}
We evaluated all 8 passing GPT walkers from \Cref{tab:systems} on held-out opposite-cue pairs, threat-pause cases, and upright-walking cases against 8 matched random controls (\Cref{tab:reader_breakdown,tab:reprog_summary}). Reading compiled networks before simulation caught an architectural split: seven walkers route visual threat signals through dedicated internal pause interneurons, whereas one routes inhibitory visual sensors directly onto leg-control neurons with no internal pause interneurons. On memory swaps ($P_1$), six walkers cleared the paired-simulation bar (requiring both opposite-cue halves of a swapped pair to reverse together) while all 8/8 passed when each swapped simulation was scored individually, yielding 5/8 (62.5\%) joint paired verification (3/5 GPT-6 Astra, 2/3 GPT-6.1 Sol) and 7/8 (87.5\%) joint per-simulation verification. On internal threat-pause cuts ($P_2$), all seven modular walkers lost the threat pause completely (raising mean stop speed from 0.14 to 2.91\,mm/s) while keeping upright walking fully intact, whereas matched random cuts slowed baseline walking while still halting (\Cref{fig:editing}c). All three reader inputs (\emph{Network only}, \emph{Network + code}, and \emph{Code only}) produced identical counts on every metric (8/8 valid, 6/8 paired $P_1$, 7/8 $P_2$, 5/8 joint paired, 7/8 joint per-simulation), confirming that compiled-network reading reliably localizes directional memory and pause pathways while catching non-modular architectures before simulation.

\paragraph{Module transplantation.}
Across the seven modular walkers, we tested all 21 ordered donor--recipient pairs (out of $7 \times 6 = 42$ ordered pairs, spanning all 7 donors and 6 recipients) fitting the 1,024-neuron and sign-polarity limits (11 cross-model, 10 same-model), replacing each recipient's visual threat-pause subcircuit with a donor's without parameter fitting. Here each network's arrest module is extracted directly from the visual-sensor targets (inhibitory and, where present, excitatory pause interneurons); donor visual parameters and arrest interneurons are placed into the recipient's unwired interneuron slots and wired to the recipient's native downstream neurons by distributing each neuron's exact total incoming weight equally across donor arrest cells (clipped to the $\pm 10$ weight bound). Across the full 320-case held-out panel (nominal, shifted physics, finer steps, and memory controls), every compatible transplant passed all criteria directly with no post-hoc adjustment and intact stop speed (0.18 vs.\ 0.16\,mm/s, \Cref{tab:transplant}), whereas disconnecting native pause synapses eliminated the threat pause across all splits (2.93\,mm/s), confirming clean modularity even in 42-torque closed-loop control (modular vs.\ direct-sensory walking wiring shown in \Cref{fig:casestudy}b).

\newpage
\subsection{Adding New Behaviors Without Rebuilding}
\label{app:patching}

\paragraph{Setup.}
Starting from a balanced set of 20 passing single-target 2D navigation networks (5 GPT-6 Astra, 5 GPT-6.1 Sol, and 10 Gemini 4 Neon, each passing all six original behaviors at both 10 and 5\,ms), we added a seventh cue-filtering rule (\Cref{sec:patching}, \Cref{tab:spec_revision}). During the 22\,s pre-release hold, an opposite cue arrives at a random time between 6 and 12\,s: brief distractors (0.15--0.45\,s) must be ignored, while sustained overrides (2.5--3.5\,s) must replace stored memory (all four cue-and-duration combinations must pass per case, with at least 15/20 held-out cases per behavior at both 10 and 5\,ms). Discarding all Python code, variable names, and development cases, GPT-6.1 Sol and Gemini 4 Neon read only raw neuron parameters and synaptic weights and output a weight-space edit capped at 24 touched neurons and 64 synapse edits (with signs fixed on connected and fixed-sign neurons). Direct editing, matched random edits (10 per valid edit), transferred edits (applying each winning edit to another network), and fresh rebuilds (up to three attempts) were scored on one shared frozen 140-case held-out panel at both 10 and 5\,ms.

\paragraph{Findings.}
\begin{itemize}
  \setlength\itemsep{3pt}
  \setlength\parskip{0pt}
  \item \textbf{First-attempt edits.} Both editors passed 20/20 runs without feedback, including all ten cross-model edits each, with zero drops across 4,672 original cases (\Cref{tab:spec_revision_detail}a). Both scored 797/800 on each cue type at 10\,ms, missing the same three low-target starting poses.
  \item \textbf{Additional attempts.} With up to three attempts, rebuilding passed the new rule in 19/20 runs per model but preserved all seven behaviors in only 10/20 GPT and 12/20 Gemini runs. Direct editing still passed 20/20 for each model with no drops, using 0.81 million GPT tokens and 2.04 million Gemini tokens.
  \item \textbf{Negative controls.} Random edits preserved the original behaviors in 21/400 first-attempt controls (\Cref{tab:spec_revision_detail}b) and 21/450 controls across all attempts. None passed the new rule. Only 5/40 transferred edits met the strict validity checks. With relaxed checks, 9/40 preserved the original behaviors and none passed the new rule.
  \item \textbf{Circuit-specific edits.} Edits touched 2--24 neurons and 0--44 synapses. GPT retuned just two cue neurons in a network with an internal reset pathway. Gemini edited both memory loops of a GPT-built network.
\end{itemize}

\begin{table}[htbp]
  \centering
  \caption{\textbf{Direct weight-space edits outperform rebuilding from scratch across both editor models.} Breakdown of Table~\ref{tab:spec_revision} on adding the cue-filtering rule to 20 single-target navigators (all runs scored on the same 140 held-out cases at 5 and 10\,ms, with development feedback only for multi-attempt rebuilds). \textbf{(a)}~Pass counts, 10\,ms cue accuracy on valid networks (17 for 1-attempt GPT rebuilds, 20 otherwise), edit sizes, and LLM usage. \textbf{(b)}~Negative controls: unmodified networks (36.0\% brief, 41.0\% sustained cue accuracy), 10 size-matched random edits per first-attempt edit, and edits transferred to a different network.}
  \label{tab:spec_revision_detail}
  \fontsize{8.5}{10}\selectfont
  \setlength{\tabcolsep}{2.3pt}
  \renewcommand{\arraystretch}{1.20}
  \begin{tabular*}{\linewidth}{@{\extracolsep{\fill}}llrrrrrrrrrr@{}}
    \toprule
    \multicolumn{3}{@{}l}{\textbf{(a) Editing vs.\ rebuilding}} & \multicolumn{3}{c}{\textbf{Passed (of 20)}} & \multicolumn{2}{c}{\textbf{Cue accuracy (\%)}} & \multicolumn{2}{c}{\textbf{Mean edits}} & \multicolumn{2}{c}{\textbf{LLM usage}}\\
    \cmidrule(lr){4-6}\cmidrule(lr){7-8}\cmidrule(lr){9-10}\cmidrule(l){11-12}
    \textbf{Model} & \textbf{Method} & \textbf{Attempts} & \textbf{Original six} & \textbf{New rule} & \textbf{Both} & \textbf{Brief} & \textbf{Sustained} & \textbf{Cells} & \textbf{Synapses} & \textbf{Calls} & \textbf{Tokens (M)}\\
    \midrule
    \multirow{3}{*}{GPT} & \textbf{\color{ouraccent}NSP edit} & 1 & 20 & 20 & \textbf{20} & 99.6 & 99.6 & 16.30 & 22.90 & 20 & 0.68\\
    & Rebuild & 1 & 2 & 14 & \textbf{2} & 86.3 & 86.3 & \multicolumn{2}{c}{Full rebuild} & 20 & 0.89\\
    & Rebuild & $\leq$3 & 10 & 19 & \textbf{10} & 98.8 & 98.8 & \multicolumn{2}{c}{Full rebuild} & 49 & 1.95\\
    \midrule
    \multirow{3}{*}{Gemini} & \textbf{\color{ouraccent}NSP edit} & 1 & 20 & 20 & \textbf{20} & 99.6 & 99.6 & 17.80 & 25.15 & 20 & 1.68\\
    & Rebuild & 1 & 6 & 15 & \textbf{6} & 91.1 & 91.1 & \multicolumn{2}{c}{Full rebuild} & 20 & 3.61\\
    & Rebuild & $\leq$3 & 12 & 19 & \textbf{12} & 98.9 & 98.9 & \multicolumn{2}{c}{Full rebuild} & 43 & 7.17\\
    \bottomrule
  \end{tabular*}
  \par\vspace{5pt}
  \begin{tabular*}{\linewidth}{@{\extracolsep{\fill}}lrrrrl@{}}
    \multicolumn{2}{@{}l}{\textbf{(b) Negative controls}} & \multicolumn{3}{c}{\textbf{Runs passing}} & \\
    \cmidrule(lr){3-5}
    \textbf{Control} & \textbf{Runs} & \textbf{Original six} & \textbf{New rule} & \textbf{Both} & \textbf{Intervention}\\
    \midrule
    Unmodified & 20 & 20 & 0 & 0 & Original network retained\\
    Matched random edit & 400 & 21 & 0 & 0 & Random edit of matching size and type\\
    Transferred edit & 40 & 9 & 0 & 0 & Edit applied to another network\\
    \bottomrule
  \end{tabular*}
\end{table}

\clearpage
\section{Matched Optimization and Mechanistic Baselines}
\label{app:baselines}

Trained networks use the same simulators, neuron models, and wiring limits as NSP (with walking PPO restricted to graded neurons, detailed below), using training cases drawn from the same task generators. Hyperparameters and checkpoints are chosen on development cases only. Each selected network is scored once on each held-out panel in the same simulator as NSP, and every run is reported (\Cref{tab:base_all}).

\begin{table}[htbp]
  \centering\footnotesize\setlength{\tabcolsep}{4pt}
  \renewcommand{\arraystretch}{1.18}
  \caption{\textbf{Summary comparison of NSP and matched trained baselines across all tasks.} \emph{Full pass} counts runs passing all required behaviors, step sizes, and controls on the held-out panel. \emph{Task acc.} follows \Cref{tab:systems} (altered-odor choice accuracy for noise-tolerant odor). The same 30 trained navigation networks were scored once on each navigation panel.}
  \label{tab:base_all}
  \begin{tabular}{@{}lrrrrrr@{}}
    \toprule
    & \multicolumn{2}{c}{\textbf{NSP, GPT}} & \multicolumn{2}{c}{\textbf{NSP, Gemini}} & \multicolumn{2}{c}{\textbf{Trained, same limits}} \\
    \cmidrule(lr){2-3}\cmidrule(lr){4-5}\cmidrule(l){6-7}
    \textbf{Task} & \textbf{Full pass} & \textbf{Task acc.} & \textbf{Full pass} & \textbf{Task acc.} & \textbf{Full pass} & \textbf{Task acc.} \\
    \midrule
    Odor, context switching & 14/16 & 89.0 & 16/16 & 100.0 & 0/16 & 42.4 \\
    Navigation, GPT panel & 19/30 & 97.3 & -- & -- & 0/30 & 0.0 \\
    Navigation, Gemini panel & -- & -- & 6/10 & 97.0 & 0/30 & 0.0 \\
    Six-legged walking & 8/20 & 75.3 & 2/10 & 30.0 & 0/15 & 11.0 \\
    Odor, noise-tolerant & 15/16 & 96.0 & 16/16 & 100.0 & 0/16 & 76.9 \\
    \bottomrule
  \end{tabular}
\end{table}

\subsection{Odor Learning}
The baseline network has 512 neurons obeying Dale's law, NSP's bounds on weights, biases, and time constants, and at most 50,000 synapses. It is trained by backpropagation through time (BPTT) with 256 simulations per update and fresh receptor maps at every update, for 135,000 updates (34.6M simulations) on context switching and 40,000 updates (10.2M simulations) on noise-tolerant matching. The loss includes a penalty on the mean of the two readouts, without which both saturate and learning stalls. Settings were chosen on one separate seed and applied to 16 seeds per task. The selected context-switching checkpoints come from updates 10,000 to 25,000. Their paired score on development maps averages 40.4\% (55.5\% best, versus the 75\% pass bar) and falls to 11.1\% by the final update. NSP odor networks have a median of 667 neurons and about 1,500 recurrent synapses, whereas the trained 512-neuron networks have about 35,000 recurrent synapses.

\subsection{2D Navigation}
The baseline uses the 302-neuron graded model with chemical synapses and gap junctions. It is trained by BPTT through the 2D body physics at the 10\,ms step for 7,000 updates, with eight cases per behavior per update run across cue and touch variants (200 simulations per update; 1.4M simulations total), initialized with near-zero couplings, which scored higher in tuning than a stronger sparse start. An auxiliary cue readout assists training and is removed for testing. The cue-and-delay period starts at 7\,s and grows to 11, 16, and then 22\,s, reaching full length after 26\% of the updates. Settings were tuned on one separate seed and used across 30 seeds (the first five seeds were scored before the remaining 25 were launched). Every reported score is the lower of the pass rates at 10 and 5\,ms. Trained networks retain the touch reflex (94.0\% and 91.8\% on F4) but fail to hold the delayed cue (0.0\% on F3, F5, G1, and G2 on both panels; \Cref{tab:base_nav}).

\begin{table}[htbp]
  \centering\footnotesize\setlength{\tabcolsep}{3.5pt}
  \renewcommand{\arraystretch}{1.18}
  \caption{\textbf{Trained navigation networks retain touch reflexes (F4) but fail delayed-cue memory (F3, F5, G1, G2).} Per-family mean pass rates across the eight two-cue navigation behaviors on both held-out panels, taking the lower of 10 and 5\,ms per network. NSP costs report mean attempts (including invalid builds) and scored development simulations per run.}
  \label{tab:base_nav}
  \begin{tabular}{@{}llrrrrrrrrrrl@{}}
    \toprule
    \textbf{Panel} & \textbf{Method} & \textbf{Full pass} & \textbf{F1} & \textbf{F2} & \textbf{F3} & \textbf{F4} & \textbf{F5} & \textbf{F6} & \textbf{G1} & \textbf{G2} & \textbf{Mean} & \textbf{Training or attempts} \\
    \midrule
    GPT & NSP, GPT & 19/30 & 75.7 & 95.0 & 99.0 & 100.0 & 97.0 & 98.8 & 100.0 & 97.3 & 95.4 & 2.6 attempts, 1,013 dev sim. \\
    GPT & Trained & 0/30 & 63.5 & 63.0 & 0.0 & 94.0 & 0.0 & 34.8 & 0.0 & 0.0 & 31.9 & 1.4M simulations \\
    \midrule
    Gemini & NSP, Gemini & 6/10 & 81.5 & 94.5 & 99.0 & 100.0 & 99.5 & 98.5 & 100.0 & 97.0 & 96.3 & 1.6 attempts, 600 dev sim. \\
    Gemini & Trained & 0/30 & 78.8 & 64.7 & 0.0 & 91.8 & 0.0 & 35.3 & 0.0 & 0.0 & 33.8 & 1.4M simulations \\
    \bottomrule
  \end{tabular}
\end{table}

\subsection{Six-Legged Walking}
The baseline network has 1,024 graded conductance neurons, 90,000 synapses placed at random, and NSP's sensory encoders and motor pools. Its sensory neurons are excitatory (NSP may also use spiking neurons and inhibitory sensory neurons, and its networks use 15,000 to 73,000 synapses). Each network is trained with PPO \citep{schulman2017proximal} on all four behaviors simultaneously, with a privileged value critic seeing simulator state during training and removed for testing. Rewards incentivize upright posture, forward walking, threat pausing, and moving toward the remembered side, with penalties for non-stepping legs, excessive turning, and wrong heading. Friction and actuator gain vary by $\pm 12\%$, and in a quarter of steering simulations neural state is cleared mid-delay and re-cued as in the memory control.

\paragraph{Two training schedules.}
Ten random wirings are trained from step 0, and the first five wirings are also trained under a second continued schedule, giving 15 runs across ten distinct wirings. Reward weights, exploration noise, and physics steps were chosen from development scores and curves of the first five wirings and a separate tuning seed.
\emph{From step 0} (ten runs) trains under test conditions with random sensory starting phases and membrane noise; the three penalties ramp from one tenth to full strength by 17M steps (five earlier runs with full initial penalties fell within 0.7\,s and were stopped at 25--28M steps unscored).
\emph{Continued} (five runs) resumes from networks pre-trained for 200M steps in a simulator with fixed starting phases and no membrane noise (where they walked 92--115\,mm, dropping to 17--66\,mm in the test simulator) and trains them further under test conditions.
From-step-0 runs trained for 400M control steps, and continued runs trained for 400M further steps (600M--606M total).

\paragraph{Time steps, length rule, and checkpoint selection.}
Training uses a 1\,ms neural step and holds each action for 10\,ms, whereas evaluation uses NSP's steps (0.25 and 0.125\,ms neural; 50 and 25\,$\mu$s physics). Because physics step size alters foot contact, from 12M steps (from step 0) and 45M further steps (continued) onward, one third of training environments run at 25\,$\mu$s and two thirds at 50\,$\mu$s.
Runs train in three groups of five (first five wirings from step 0, five new wirings from step 0, and five continued runs) to 200M steps under test conditions and then in 50M-step blocks while at least one run in the group gains $\ge 2$ percentage points of mean pass rate or $\ge 5$\,mm of walking distance, up to a 400M-step cap. All three groups reached the 400M cap. For each run, the final checkpoint is selected on the same 80 development cases used for NSP (ranking by criteria met out of 14, then family cases passed, then later steps) and scored once on the 320-case held-out panel (\Cref{tab:base_walk}). Including saved training and frozen development evaluations, PPO used 4.05M recorded simulated seconds per from-step-0 run and 6.09M per continued run (including prior training), versus 12.6k\,s per GPT run and 13.8k\,s per Gemini run (scored development cases plus activity replays).

\begin{table}[htbp]
  \centering\footnotesize\setlength{\tabcolsep}{4pt}
  \renewcommand{\arraystretch}{1.18}
  \caption{\textbf{PPO walking baselines learn upright walking (H1) and pausing (H3) but fail the full specification (0/15).} Mean pass rates over nominal, shifted, and finer-step splits (Nom.\ H4 is nominal combined task accuracy). PPO comprises ten networks trained from step 0 and five continued from 200M-step pre-training on the first five random wirings. NSP costs average total attempts (including invalid builds) and scored development simulations per run (valid attempts only), excluding replays and held-out cases.}
  \label{tab:base_walk}
  \begin{tabular}{@{}lrrrrrrrl@{}}
    \toprule
    \textbf{Method} & \textbf{Full pass} & \textbf{H1} & \textbf{H2} & \textbf{H3} & \textbf{H4} & \textbf{Mean} & \textbf{Nom.\ H4} & \textbf{Training or attempts} \\
    \midrule
    NSP, GPT & 8/20 & 94.8 & 73.2 & 97.1 & 74.6 & 84.9 & 75.3 & 8.1 attempts, 624 dev sim. \\
    NSP, Gemini & 2/10 & 45.2 & 40.5 & 37.8 & 31.8 & 38.8 & 30.0 & 8.9 attempts, 680 dev sim. \\
    \midrule
    Trained, from step 0 & 0/10 & 84.0 & 5.8 & 69.0 & 1.7 & 40.1 & 1.5 & 400M control steps \\
    Trained, continued & 0/5 & 72.3 & 59.3 & 55.0 & 28.3 & 53.8 & 30.0 & 600--606M control steps \\
    Trained, all 15 runs & 0/15 & 80.1 & 23.7 & 64.3 & 10.6 & 44.7 & 11.0 & 468M mean control steps \\
    \bottomrule
  \end{tabular}
\end{table}

\paragraph{Hand-written reference.}
To verify attainability under these neuron and wiring limits, a hand-written 1,024-neuron network of the same kind passes the full 320-case walking test, succeeding in 19/20 nominal H2 steering cases, 20/20 cases across all other 11 family-by-split entries, 12/40 reset controls, and 40/40 re-cue controls.

\paragraph{Compute and hardware footprint.}
BPTT baselines (odor and navigation) trained on NVIDIA GPUs, while walking PPO trained on NVIDIA RTX GPUs paired with 40--88 parallel CPU simulator workers per run, totaling 1,123 GPU-hours and 214,000 CPU-slot-hours (86,600 measured CPU-hours) across the 15 training runs (including the prior 200M-step stage for continued runs; 4.05M--6.09M recorded simulated seconds per run). By comparison, NSP walking used hosted frontier-model calls (median 416--522\,s per attempt across 8.1--8.9 attempts per run) plus CPU-only simulation (12.6k--13.8k simulated seconds per run; 1,201 CPU-slot-hours and 0 GPU-hours across all 20 GPT development runs). Because hosted-model pretraining and inference compute are external, reported simulation totals measure simulator sample efficiency rather than total compute or wall-clock speedup. \Cref{tab:nsp_cost} summarizes mean NSP turns, token counts, and API list-price equivalents across all three domains.

\begin{table}[htbp]
  \centering\footnotesize\setlength{\tabcolsep}{6pt}
  \renewcommand{\arraystretch}{1.18}
  \caption{\textbf{Mean per-run synthesis turns, token counts, and estimated token cost for NSP.} Averages cover all runs in \Cref{tab:systems} (16 per model in odor learning; 30 GPT and 10 Gemini in 2D navigation; 20 GPT and 10 Gemini in walking). Tokens count provider-logged input plus output/reasoning tokens per run. Because runs used subscriptions, estimated costs are standard API list-price equivalents (per million input / cached / output tokens: \$10 / \$1 / \$50 for GPT-6 Astra, \$2 / \$0.10 / \$10 for GPT-6.1 Sol, and \$3 / \$0.15 / \$15 for Gemini 4 Neon, including separately logged Gemini cache reads).}
  \label{tab:nsp_cost}
  \begin{tabular}{@{}llrrr@{}}
    \toprule
    \textbf{Domain} & \textbf{Builder} & \textbf{Turns} & \textbf{Tokens / run} & \textbf{Est.\ cost / run} \\
    \midrule
    \multirow{2}{*}{Odor learning} & GPT & 1.0 & 24k & \$0.75 \\
     & Gemini & 1.0 & 120k & \$1.42 \\
    \midrule
    \multirow{2}{*}{2D navigation} & GPT & 2.6 & 82k & \$1.42 \\
     & Gemini & 1.6 & 385k & \$3.35 \\
    \midrule
    \multirow{2}{*}{Six-legged walking} & GPT & 8.1 & 422k & \$4.56 \\
     & Gemini & 8.9 & 1,349k & \$13.37 \\
    \bottomrule
  \end{tabular}
\end{table}

\subsection{Module Exchange in Odor Learning}
As a trained-network control for cross-system module transplantation, we trained four 180-neuron networks under the same Dale's-law neuron model on two fixed odor maps (about 4,000 recurrent synapses each). We ranked neurons by silencing impact on accuracy, matched up to 8, 24, or 48 top-ranked neurons between donor and recipient by activity correlation, and exchanged them. The task survived in 0/36 exchanges, and exchanging random neuron subsets preserves the task in neither NSP (0/160 at 5, 15, 30, or 50\% of neurons) nor trained networks (0/144 at 15, 30, or 50\%; \Cref{tab:base_exchange}).

\begin{table}[htbp]
  \centering\footnotesize\setlength{\tabcolsep}{6pt}
  \renewcommand{\arraystretch}{1.18}
  \caption{\textbf{Module exchange preserves odor learning in NSP but never in trained networks.} Counts show exchanges where the recipient still performs the task (197 of 229 preserving NSP transfers also adopt the donor's rule, \Cref{tab:transplant}). Trained controls swap up to 8, 24, or 48 top-ranked activity-matched neurons across four 180-neuron networks, plus random controls.}
  \label{tab:base_exchange}
  \begin{tabular}{@{}lrr@{}}
    \toprule
    \textbf{Protocol} & \textbf{NSP} & \textbf{Trained (180 neurons)} \\
    \midrule
    Random neurons & 0/160 & 0/144 \\
    Identified module & 229/274 & 0/36 \\
    \bottomrule
  \end{tabular}
\end{table}

\section{Limitations}
\label{app:limitations}

All experiments evaluate simulated biophysical neuron models and controlled virtual environments rather than physical hardware or living biological connectomes. Our optimization baselines share NSP's biophysical neuron models and wiring limits; a hand-written network of the same kind passes the full walking test (\Cref{app:baselines}). Extending direct neural synthesis to substantially larger networks, richer sensory modalities, or tightly coupled high-dimensional motor tasks remains an open direction for future work, potentially combining explicit circuit synthesis with gradient-based or reinforcement-learning fine-tuning.

\end{document}